\documentclass[lettersize,journal]{IEEEtran}
\usepackage{algorithmic}
\usepackage{algorithm}
\usepackage{array}
\usepackage[caption=false,font=normalsize,labelfont=sf,textfont=sf]{subfig}
\usepackage{textcomp}
\usepackage{stfloats}
\usepackage{url}
\usepackage{verbatim}
\usepackage{graphicx}
\usepackage{cite}

\usepackage{amsmath,amssymb,amsfonts}
\usepackage{multirow}%
\usepackage{booktabs}
\usepackage{xcolor}
\usepackage{makecell}

\usepackage{enumitem}
\usepackage{hyperref}
\usepackage{pdfpages}
 
\usepackage{footnote}

\definecolor{ratinggreen}{RGB}{40, 167, 69}  
\definecolor{ratingyellow}{RGB}{255, 193, 7} 
\definecolor{ratingred}{RGB}{220, 53, 69}    

\newcommand{\yellowbullet}{\textcolor{ratingyellow}{\bullet}} 
\newcommand{\redbullet}{\textcolor{ratingred}{\bullet}}
\newcommand{\greensquare}{\textcolor{ratinggreen}{\blacksquare}}

\newcommand{\yellowtriangle}{\textcolor{ratingyellow}{\blacktriangle}}

\newcommand{\red}[1]{\textcolor{black}{#1}}

\newcommand{\greencheck}{{\color{green!70!black}\checkmark}}  
\newcommand{\redcross}{{\color{red!70!black}\boldsymbol{\times}}} 

\newcommand{\changes}[1]{#1}

\begin{document}

\title{SlicerCR: Open-Source Continuum Robot Visualization and Control Architecture in 3D Slicer}

\author{Letian Ai, Chang Zhou, Yifan Wang, Samuel Wilcox, Aravindan Kolandaivelu, Junichi Tokuda, and Yue Chen%
\thanks{This work was supported in part by the National Science Foundation (NSF) Faculty Early Career Development Program (CAREER) under Award 2339202, in part by the Foundational Research in Robotics (FRR) under Award 2514173, and in part by the National Institutes of Health (NIH) under Award R01NS116148, Award R01EB034359, Award R01EB038279, and Award 1R01HL183894. \textit{(Corresponding author: Yue Chen.)}}%
\thanks{Letian Ai, Chang Zhou, and Yifan Wang are with the George W. Woodruff School of Mechanical Engineering, Georgia Institute of Technology, Atlanta, GA 30332 USA (e-mail: lai30@gatech.edu; czhou368@gatech.edu; wangyf@gatech.edu).}%
\thanks{Samuel Wilcox is with the Wallace H. Coulter Department of Biomedical Engineering, Georgia Institute of Technology, Atlanta, GA 30332 USA (e-mail: swilcox33@gatech.edu).}%
\thanks{Aravindan Kolandaivelu is with the School of Medicine, Johns Hopkins University, Baltimore, MD 21218 USA (e-mail: akoland1@jhmi.edu).}%
\thanks{Junichi Tokuda is with the Department of Radiology, Brigham and Women's Hospital, Harvard Medical School, Boston, MA 02115 USA (e-mail: tokuda@bwh.harvard.edu).}%
\thanks{Yue Chen is with the Wallace H. Coulter Department of Biomedical Engineering, Georgia Institute of Technology/Emory University, Atlanta, GA 30332 USA (e-mail: yue.chen@bme.gatech.edu).}%
}

\makeatletter
\def\ps@IEEEtitlepagestyle{%
  \def\@oddhead{\parbox{\textwidth}{\centering\footnotesize This work has been submitted to the IEEE for possible publication. Copyright may be transferred without notice, after which this version may no longer be accessible.}}%
  \let\@evenhead\@oddhead
  \def\@oddfoot{}\def\@evenfoot{}}
\makeatother

\markboth{}{Ai \MakeLowercase{\textit{et al.}}: SlicerCR: Open-Source Continuum Robot Visualization and Control Architecture in 3D Slicer}


\maketitle

\begin{abstract}
Continuum robots have demonstrated remarkable potential in minimally invasive surgery owing to their slender structures, mechanical compliance, and high dexterity. However, there is a lack of a framework that seamlessly integrates continuum robot visualization, control, and image guidance for efficient operations. This paper presents Slicer Continuum Robot (SlicerCR), an open-source architecture built on 3D Slicer for real-time continuum robot visualization by extending conventional Unified Robot Description Format (URDF) concept. The framework also supports dedicated communication for robot control as well as integration of sensor feedback via TCP/IP, UDP, and serial protocols. The robot shape was computed and updated in the 3D Slicer scene at real-time rates of 37–92 Hz. Application directed functionality of SlicerCR was validated by three representative use cases: 1) a continuum-robot-assisted 3D reconstruction, 2) a catheter training simulator, and 3) a robotic catheter navigation framework. SlicerCR creates a unified, modular, and cross-platform visualization and control foundation for developing image-guided continuum robot applications. The seamless integration of visualization and control has strong potential to accelerate development and facilitate rapid translational research in continuum robots. The source code is available at \text{\url{https://github.com/BM2Lab/SlicerCR}}.

\end{abstract}


\section{Introduction}
\label{sec:introduction}
\begin{figure}[t]
\centering 
\includegraphics[width=\columnwidth]{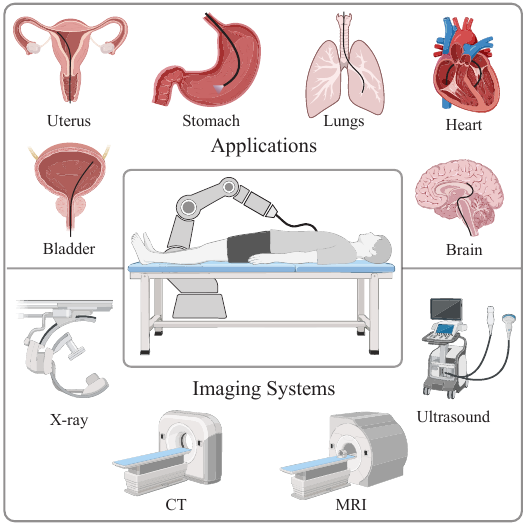}
\caption{Medical applications of continuum robots and associated imaging systems. 
}\label{fig:CR applications}
\end{figure}

\IEEEPARstart{C}{ontinuum} robots are of increasing interest in medical \cite{burgner2015continuum, ma2025magnetic} and industrial applications \cite{dong2017development}.  In particular, they show great effectiveness in performing minimally invasive surgeries (MIS), due to their slender shape, flexible structure, and superior dexterity \cite{dupont2022continuum}. These systems are typically combined with  different imaging modalities such as optical, ultrasound, X-ray fluoroscopy, Computed Tomography (CT), and Magnetic Resonance Imaging (MRI), as shown in Fig. \ref{fig:CR applications}.  For instance,  MRI compatible concentric tube robots  have been  developed for intracerebral hemorrhage evacuation \cite{gunderman2023non,gunderman2024towards}.  In cardiac procedures, 
catheter robotic systems have been developed and deployed using guidance from a range of imaging modalities, including MRI \cite{wang2024mr-con, hao2024free}, ultrasound \cite{kesner2014robotic}, and fluoroscopy \cite{saliba2006novel}.

Software systems that accurately and intuitively visualize procedural devices in the context of imaged surroundings are required in order to efficiently perform image guided robotic interventions. However, \red{the lack of a standardized system} for visualizing continuum robotic devices and imaged surroundings limits progress in this field.  Current vendor specific platforms have focused on visualizing steerable, tendon driven catheters within image “road-maps” obtained by segmenting CT, MRI, or ultrasound images \cite{ptaszek2018novel,tovia2017use, hsu2022performance}. However, these systems are proprietary so not generally available for research prototyping and require internal resources for \red{re-implementation} of common features like image segmentation and translating device location information into device visualizations.  
Open-source libraries like the Visualization Toolkit (VTK) \cite{schroeder2000visualizing} and the Robot Operating System (ROS) are increasingly adopted for implementing common image visualization and robot control tasks, but additional tools are required for control and device visualization of continuum-robotic procedures. 


RViz, a well-known robot-visualization platform,  supports versatile robotic tools within ROS ecosystem, including  robot model rendering, displaying sensor data, and visualizing kinematic tree \cite{kam2015rviz}. Though it effectively leverages the benefits of ROS, it lacks the support to display medical images and thus falls short in medical robot navigation. In view of this, several works have focused on integrating ROS with 3D Slicer, an open-source medical image visualization and analysis platform under continuous community-driven development \cite{fedorov20123d}. For instance, a recent study by Connolly \textit{et al.} introduces an integrated solution, termed SlicerROS2  \cite{connolly2024slicerros2}. It  bridges  ROS2 with 3D Slicer to achieve robot  rendering and real-time data exchange between robotic systems and medical imaging modalities, thereby supporting image-guided robotic interventions. Similarly, Sahu \textit{et al.} developed Enhanced Navigational toolkit for Robotic Interventions (ENTRI) that integrates 3D Slicer,  ROS2, with the Asynchronous Multi-Body Framework (AMBF) \cite{varier2022ambf}. ENTRI is therefore able to provide navigation by synchronizing the visualization of robot kinematics and medical imaging \cite{sahu2024entri}. An earlier implementation that focused on communication layer was provided by the ROS-IGTL-Bridge, which enables cross-platform data sharing between ROS and medical image computing platforms \cite{frank2017ros}. 
While these architectures leverage Slicer's extensive medical image visualization and processing capabilities, as well as ROS's strengths in robot control, they are limited to rigid robot representations and cannot effectively model continuously deforming continuum robots, which forms the motivation of this paper.


\begin{table*}[t]
\caption{Feature Summary  of the State-of-the-Art Robot Navigation and Visualization Systems.}
\centering
\label{tab:Software Comparison}
\resizebox{\textwidth}{!}{
\renewcommand{\arraystretch}{1.5}
\begin{tabular}{l*{8}{c}}
\toprule
\makecell{\textbf{Software}}& \makecell{\textbf{Programming}\\\textbf{Language}}&  \makecell{\textbf{Medical Image }\\\textbf{Display}}& \makecell{\textbf{Native to}\\\textbf{3D Slicer}} & \makecell{\textbf{Rigid Robot}\\\textbf{Visualization}} & \makecell{\textbf{Continuum Robot}\\\textbf{Visualization}}& \makecell{\textbf{Installation}} &\makecell{\textbf{Ease of Use}}& \makecell{\textbf{Second}\\\textbf{ Development}}    \\
\midrule
Rviz \cite{kam2015rviz}    & C++ / Python      & $\redcross$   & $\redcross$ & $\greencheck$ & $\redcross$ & $\yellowtriangle$   & $\greensquare$ &$\yellowtriangle$ \\
\red{SlicerROS2} \cite{connolly2024slicerros2}     & C++ / Python     & $\greencheck$ & $\redcross$ & $\greencheck$ & $\redcross$ &$\yellowtriangle$    & $\yellowtriangle$ & $\redbullet$ \\
ENTRI \cite{sahu2024entri}          & C++ / Python       & $\greencheck$ & $\redcross$ & $\greencheck$ & $\redcross$ &$\yellowtriangle$    & $\yellowtriangle$ &$\yellowbullet$ \\
ROS-IGTL-Bridge \cite{frank2017ros}& C++       & $\greencheck$ & $\redcross$ & $\redcross$ & $\redcross$ &$\greensquare$       & $\yellowtriangle$ &$\yellowtriangle$ \\
\textbf{SlicerCR}    & Python    & $\greencheck$ & $\greencheck$ & $\greencheck$ &$\greencheck$ &$\greensquare$  & $\greensquare$  & $\greensquare$ \\
\bottomrule
\multicolumn{9}{l}{\footnotesize Note: $\greencheck$ indicates supported feature while $\redcross$ indicates non-supported. For performance, $\greensquare$ indicates excellent performance, $\yellowtriangle$ indicates moderate, $\redbullet$ \red{indicates poor}. } 
\end{tabular}}
\end{table*}

To bridge the gap above, we propose the Slicer Continuum Robot (SlicerCR) architecture, a unified framework that enables real-time visualization and control of continuum robots for image-guided interventions. The architecture is developed based on 3D Slicer and leverages its extensible modular design and rich application programming interface (API). Hence, SlicerCR ensures high usability, portability, and ease of integration with existing research and clinical workflows. To represent continuum robots, we extend the Unified Robot Description Format (URDF) to support continuum robot representations. 
Furthermore, 
SlicerCR incorporates a comprehensive communication backbone supporting TCP/IP, UDP, and serial communication protocols that enables reliable real-time interaction between the Slicer environment and external robotic hardware systems. \changes{Since SlicerCR renders the robot shape computed by the user's own model and exchanges robot states and commands through standard protocols, it accommodates the diverse modeling and control approaches of continuum robots \cite{webster2010design,rucker2010geometrically,zhou2020modeling}.}
This design facilitates rapid prototyping, deployment, and validation of medical continuum robotic systems in both research and translational  applications.

Our contributions are as follows:
\begin{itemize}
      \item A unified continuum robot representation method by extending URDF concept.
    \item An open-source 3D Slicer architecture enabling real-time visualization and control of continuum robots.
    \item Comprehensive evaluations to demonstrate the potential of SlicerCR.
\end{itemize}

\begin{figure*}[t]
\centering 
\includegraphics[width=\textwidth]{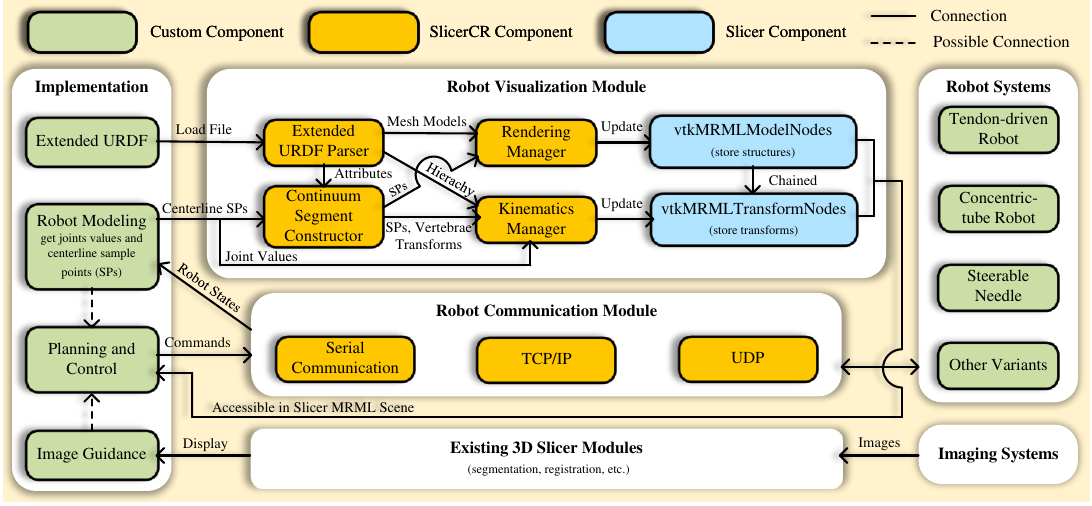}
\caption{SlicerCR schematic diagram. SlicerCR consists of a robot visualization module and a robot communication module. During implementation, the visualization module is used for updating robot visualization and generating accessible model and kinematics data. The communication module is used for bi-directional data communication between 3D Slicer and external robotics systems. External imaging systems can be connected with existing 3D Slicer modules for intraoperative image guidance. 
}\label{fig:SlicerCR_framework}
\end{figure*}

\section{Methodology}
\subsection{Overall Architecture Design}\label{overall architecture}

The desired functionality of SlicerCR is to visualize the continuum robots within surgical scenes and enable real-time control during intervention. To fulfill these requirements, SlicerCR integrates two modules: a continuum robot visualization module and a communication module. As illustrated in Fig. \ref{fig:SlicerCR_framework}, the  visualization module visualizes continuum robots by parsing an extended URDF file and \red{updating} the robot rendering according to robot joint values and sample points (SPs), which are generated by the user’s robot modeling pipeline. The SPs are leveraged to encode the shape of continuum robots, with their formulation and usage discussed in detail in Sec.\ref{Rendering Manager} and Sec.\ref{SP constrcution}. The communication module establishes bidirectional data exchange between 3D Slicer and external robotic systems, enabling the acquisition of robot states as well as the transmission of control commands. In this architecture, SlicerCR functions as the high-level spatial and kinematic control hub, while low-level motor actuation is deferred to external hardware.
When combined with external imaging systems and existing Slicer modules, such as Slicer DICOM module, OpenIGTLink \cite{tokuda2009openigtlink} and PLUS Toolkit \cite{lasso2014plus}, the framework supports intraoperative image guidance alongside real-time continuum robot visualization and control. 

A core technique employed by 3D Slicer is the Medical Reality Markup Language (MRML) that represents various data types used for medical applications, where each type of data is structured as an MRML node. Slicer uses MRML scene to organize MRML nodes and make them accessible across different Slicer modules. The robot visualization module effectively stores and exposes robot transforms and structures by  leveraging \textit{vtkMRMLTransformNode} and \textit{vtkMRMLModelNode}, whose schemes are discussed in Sec. \ref{Rendering Manager} and Sec. \ref{kinematics manager}. Custom implementation logic can utilize the information stored in MRML nodes to construct motion planning and control schemes, as showcased in Sec. \ref{use case: navigation}.


SlicerCR is implemented as a Python-based scripted module within Slicer, simplifying installation, avoiding error-prone and time-consuming compilation, and improving cross-platform accessibility. 
This design allows SlicerCR to function as a plug-and-play solution that supports seamless integration and efficient secondary development for research. A comprehensive comparison between SlicerCR and other frameworks is provided in Table \ref{tab:Software Comparison}.

\subsection{Robot Visualization Module} \label{robot visualization module}
\subsubsection{Design Rationale of Robot Visualization Module} \label{reasoning of structure}
Over the past two decades, a wide range of continuum robots have been proposed in the literature 
\cite{burgner2015continuum,russo2023continuum, dupont2022continuum,da2020challenges}. In this work, we adopt a structure-based categorization for these continuum robots, as visualization within SlicerCR depends primarily on geometric form. Prior review papers \cite{burgner2015continuum,da2020challenges} organize continuum robots by structural characteristics—most commonly into backbone robots, concentric-tube robots (CTRs), and steerable needles (SNs). 
Note that tendon-driven designs commonly incorporate spacer disks for tendon routing \cite{burgner2015continuum}, whereas a more general term, vertebrae, is used in \cite{russo2023continuum} to denote these spacer elements. Accordingly, the proposed SlicerCR module should provide dedicated mechanisms for visualizing vertebrae-based structures. In light of this, the visualization module uses SPs to parameterize curves and embody them as structural components such as backbones and tendons.

\changes{The SPs can be computed by a wide range of kinematics and mechanics models, including constant-curvature models \cite{webster2010design}, Cosserat-rod models \cite{rucker2010geometrically}, modal-based models \cite{chen2021modal}, learning-based models \cite{loutfi2020learning}, and models tailored to specific surgical designs \cite{zhou2020modeling}.} To maintain efficiency and broad applicability, SlicerCR does not enforce any specific  modeling approach, as modeling itself is beyond the scope of this work. Instead, users may implement whichever modeling method is most suitable in their specific pipeline and pass the SPs into the visualization module. This scheme efficiently generalizes SlicerCR in supporting various kinematics modeling.


\subsubsection{Extended URDF Parser}\label{Extended URDF}
To represent the structure of continuum robots, SlicerCR extends URDF concept to define continuum robot components and implements a parser to extract the elements. A URDF file is an XML-based format that describes the  kinematic structure and physical properties of a robot, supporting robot visualization and simulation. For rigid robots, it typically consists of the following elements and subelements:

\begin{itemize}
    \item \texttt{<Link>}: Rigid component of a robot such as manipulator arms, wheels, and other attachments. Its subelement \texttt{<visual>} stores the file address of the mesh model. 
    \item \texttt{<Joint>}: Connection and motion pattern between links such as fixed, revolute, and prismatic joints. Its subelements include \texttt{<origin>}, \texttt{<parent>}, \texttt{<child>}, and \texttt{<axis>}.
\end{itemize}

\begin{figure}[t]
\centering 
\includegraphics[width=\columnwidth]{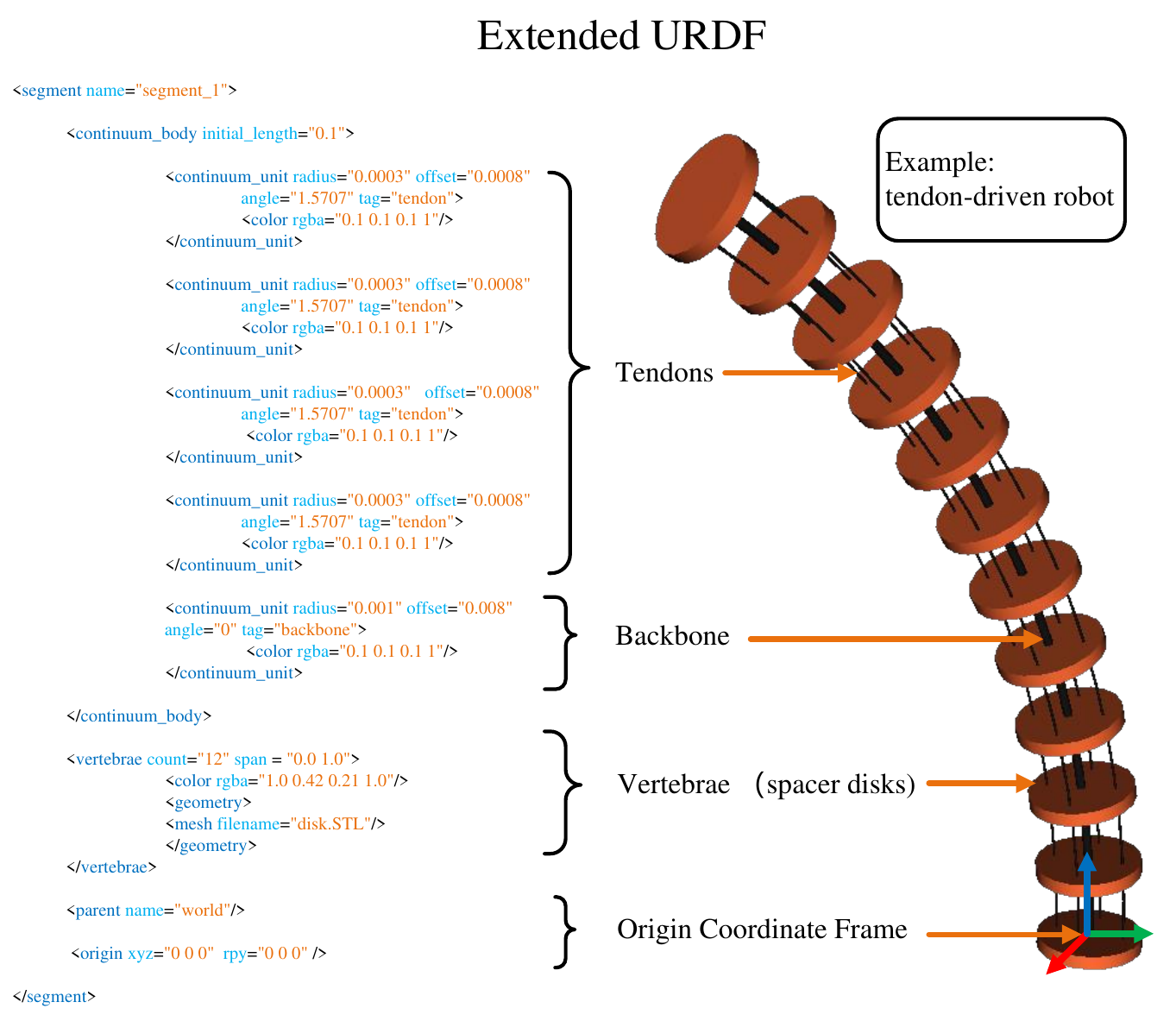}
\caption{Extended URDF for a TDR. Four tendons and one backbone are defined by five \texttt{<continuum unit>}s, while spacer disks are determined by \texttt{<vertebrae>}. Notably, \texttt{<continuum unit>} uses subelement \texttt{<color>} to assign colors while the mesh file address of the disk is  specified  by \texttt{<geometry>}. Kinematic relationship with respect to the world coordinate frame is determined by \texttt{<parent>} and \texttt{<origin>}. }\label{fig:URDF Example}
\end{figure}

For continuum robots, \textit{segment} is a commonly used term that characterizes  the number of sections along the robot body. In addition, it sketches out the structure and reflects the dexterity, as more segments usually indicate higher degrees of freedom (DOF). In view of this, we define \texttt{<segment>} as the highest-level structural component of a continuum robot and arrange its key elements as follows:


\begin{itemize}\item \texttt{<segment>}: Highest-level unit used to define continuum robot. 
\begin{itemize}
\item  \texttt{<parent>}: Attribute that indexes the parent robot component.
\item \texttt{<origin>}: The transformation offset with respect to the parent component.

\item \texttt{<continuum body>}: The container that holds multiple \texttt{<continuum unit>}s.
\begin{itemize}
    \item \texttt{<continuum unit>}: The fundamental element used to describe the properties of the  robot shape. Three attributes differentiate each unit: \texttt{<radius>}, \texttt{<offset>}, and \texttt{<angle>}, whose uses are elaborated in Sec. \ref{SP constrcution}. 
\end{itemize}
\item \texttt{<vertebrae>}: The key element that describes vertebrae in continuum robots and has parameters of \texttt{<count>} and \texttt{<span>}. 
\end{itemize}
\end{itemize}
Fig. \ref{fig:URDF Example} presents an exemplar tendon-driven robot (TDR) using the extended URDF scheme.

Several other frameworks support the representation of continuum structures, including CatheSim \cite{jianu2024cathsim}, SoMo \cite{graule2021somo}, and Elastica \cite{naughton2021elastica}. CatheSim and SoMo approximate deformable structures using rigid bodies, respectively, which require multiple links and joints to represent a curved backbone or repeated spacer disks. Elastica provides high-fidelity Cosserat-rod modeling but primarily targets mechanics simulation. In contrast, the proposed extended URDF provides a concise yet comprehensive structural representation that accommodates diverse continuum robot architectures, as demonstrated in \ref{Evaluation of rendering}.


\subsubsection{Rendering Manager} \label{Rendering Manager}
The rendering manager leverages the strength of VTK, the visualization backend of 3D Slicer, to render both rigid and continuum structures. For rigid components, VTK loads mesh files, whose file paths are specified in the extended URDF, and stores them in \textit{vtkMRMLModelNode}s. Each node defines its geometry using \textit{vtkPolyData}, a data type that encapsulates the points, topology, and vertex attributes of the mesh. However, predefined mesh files are geometrically static and unsuitable for representing deformation. To address this limitation, SlicerCR implements dynamically updated \textit{vtkMRMLModelNode} for continuum structures.

As discussed in Section~\ref{reasoning of structure}, SPs are used to encode the shape of continuum structures. Accordingly, the rendering manager constructs the \textit{vtkPolyData} of a \textit{vtkMRMLModelNode} using these SPs. Continuum components are rendered through a two-step VTK pipeline that produces smooth tube-like structures. First, a \textit{vtkPolyLine} object receives the SPs and constructs straight line segments between consecutive points. This polyline is then passed to a \textit{vtkTubeFilter}, which generates \textit{vtkPolyData} with a tubular surface structure. The resulting \textit{vtkPolyData} is subsequently assigned to the corresponding \textit{vtkMRMLModelNode}. 
When new SPs are provided by the continuum segment constructor (Sec. \ref{SP constrcution}), the \textit{vtkMRMLModelNode} is updated accordingly. By this means, SlicerCR enables continuous deformation and embodies SPs as deformable components.


\subsubsection{Continuum Segment Constructor} \label{SP constrcution} The constructor is designed to efficiently process SPs and manage vertebrae distribution.
Note that a \texttt{<segment>} may have multiple \texttt{<continuum unit>}s, making it cognitively demanding and labor-intensive to assign SPs to each one. For instance, a four-tendon-driven robot would necessitate five sets of SPs to describe one backbone and four tendons. In this case, SlicerCR only needs the centerline SPs rather than requiring SPs for all individual structures. To achieve this, the segment constructor implements the strategy that automatically constructs the SPs for each \texttt{<continuum unit>} based on the centerline SPs, as shown in Fig. \ref{fig:SlicerCR_framework}. 

\begin{figure}[t]
\centering 
\includegraphics[width=\columnwidth]{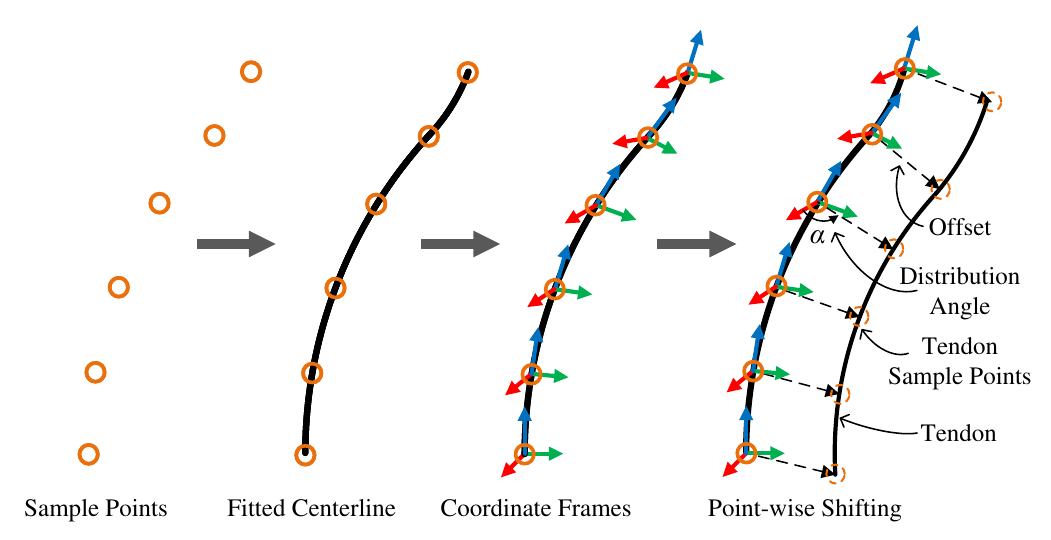}
\caption{SP construction for an offset continuum unit, illustrated using a tendon. A centerline is fitted to the input SPs, rotation-minimizing frames are constructed along the fitted curve using the double-reflection method in \cite{wang2008computation}, and the tendon SPs are generated by point-wise shifting according to the specified offset and distribution angle $\alpha$.}\label{fig:segment_kinematics}
\end{figure}

Specifically, the constructor first defines a local coordinate frame (body frame) at each SP, as illustrated in Fig.~\ref{fig:segment_kinematics}. The centerline is reconstructed by fitting a cubic B-spline to the provided SPs, from which the corresponding tangent vectors are computed. Constructing an SP frame requires specifying both the tangent direction and the orientations of the two transverse axes. Although the tangent uniquely determines the local \(z\)-axis, the transverse axes remain undetermined up to a rotation about the tangent. Excessive twist or discontinuity between consecutive frames can therefore introduce artificial rotation into the rendered continuum units and vertebrae. To ensure continuous frame propagation with minimal artificial twist, SlicerCR constructs a rotation-minimizing frame (RMF) along the fitted centerline. An RMF is a moving frame that undergoes no instantaneous rotation about the local tangent \cite{wang2008computation}. Given the centerline points and their unit tangents, the SP frames are constructed using the double-reflection method proposed by Wang \textit{et al.}~\cite{wang2008computation}.

A \texttt{<continuum unit>} has three geometric attributes, where \texttt{<radius>} specifies the tube radius rendered by VTK and \texttt{<offset>} together with \texttt{<angle>} defines its spatial displacement relative to the centerline. As shown in Fig. \ref{fig:segment_kinematics}, a tendon requires a nonzero offset and a distribution angle, $\alpha$, to be positioned around the backbone.  In forming a new set of SPs, simply shifting the centerline SPs with a uniform displacement will result in an unrealistic representation. For instance, a deformed TDR as shown in Fig. \ref{fig:URDF Example} would incorrectly exhibit a horizontally aligned distal disk, contradicting physical reality. Instead, SlicerCR performs a point-wise shifting to account for a more accurate representation. This is more realistic because when the intersection between the disk and the tendons as the SPs is taken, they are fixed with respect to the disk center. Hence, the SPs can be considered as point-wise shifting of the disk center point. To achieve the operation, the \texttt{<offset>} and \texttt{<angle>} values are applied to each centerline SP to form a new set of SPs. 


In \texttt{<vertebrae>}, two parameters are used to describe their spatial distribution: \texttt{<count>}, denoting the number of vertebrae, and \texttt{<span>}, a two-element tuple within the range $[0,1]$. The \texttt{<span>} specifies the normalized start and end positions of the vertebrae which are uniformly distributed along the segment. For example, with $\text{count}=4$ and $\text{span}=[0.2,0.8]$, the vertebrae are located at relative positions $[0.2,0.4,0.6,0.8]$ along the \texttt{<segment>}. The coordinate frames of each vertebra element are constructed using the same procedure as that of the SPs. The two parameters, together with the coordinate frame construction scheme, enable flexible yet simple control over the appearance and distribution of vertebrae.

\begin{figure*}[p]
\centering 
\includegraphics[width=\textwidth]{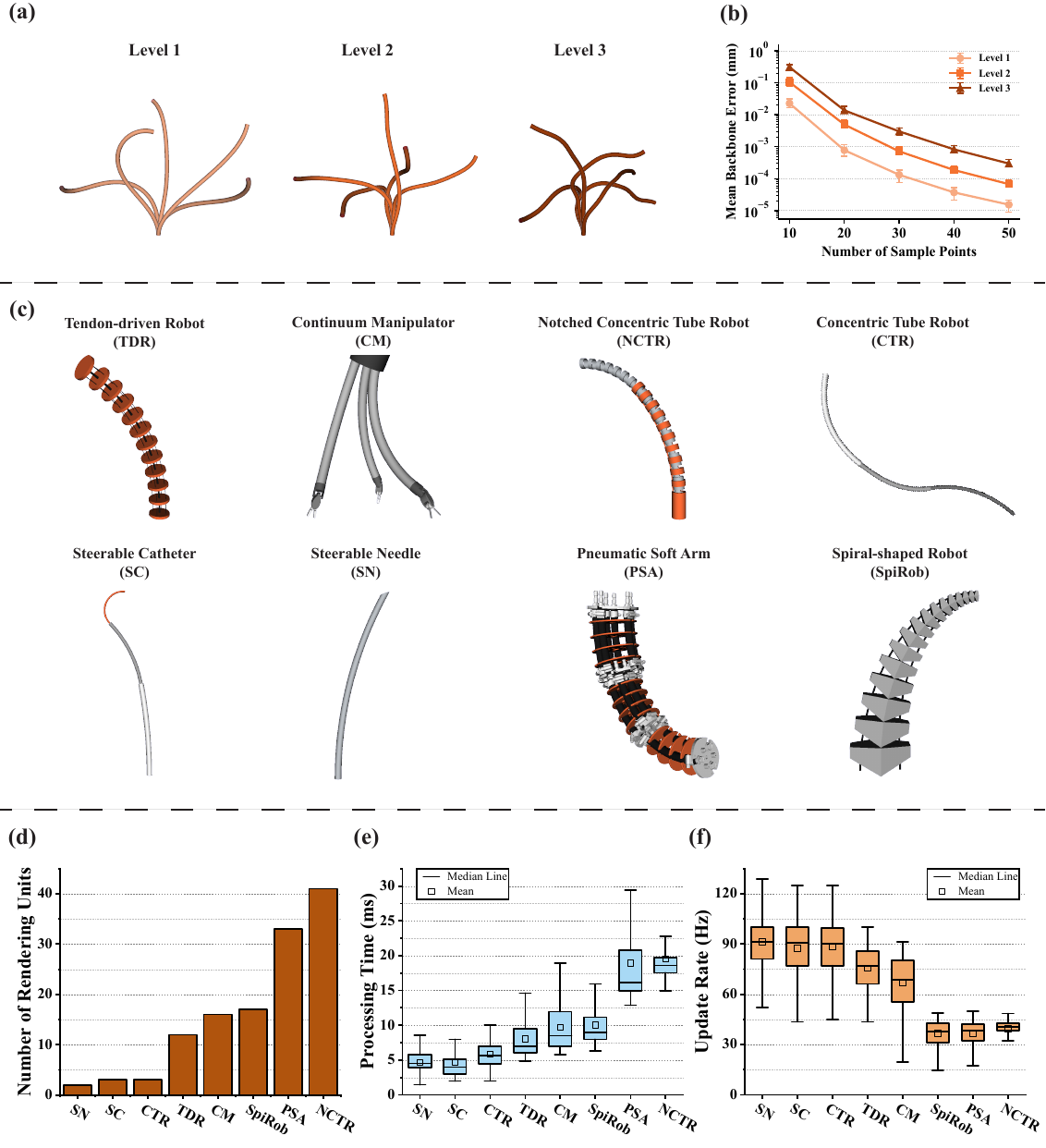}
\caption{\changes{Performance evaluation of SlicerCR. (a) Random 3D backbone shapes rendered by SlicerCR at three complexity levels, defined by curvature B-splines with 4, 8, and 16 control points; five of the 50 shapes per level are overlaid. (b) Mean backbone error versus the number of SPs.  Each marker is the median and each error bar is the interquartile range (IQR) over 50 shapes per level. (c) Visualization examples of eight types of continuum robots: tendon-driven robot (TDR) \cite{amanov2021tendon}, continuum manipulator (CM), notched concentric tube robot (NCTR) \cite{oliver2021concentric}, concentric tube robot (CTR) \cite{webster2009closed}, steerable catheter (SC) \cite{hu2018steerable}, steerable needle (SN) \cite{webster2006nonholonomic}, pneumatic soft arm (PSA) \cite{azizkhani2025dynamic}, and spiral-shaped robot (SpiRob) \cite{wang2025spirobs}. (d) Number of rendering units for each robot, where each independently rendered rigid component (e.g., a link or vertebra) or continuum component (e.g., a backbone or tendon) is counted as one unit. (e) Box plot of the processing time of the visualization module. (f) Model-to-scene update rate.}
}\label{fig:performance_evaluation_v2}
\end{figure*}


\subsubsection{Kinematics Manager} \label{kinematics manager}
Spatial transforms in Slicer are stored in \textit{vtkMRMLTransformNode}, which can be chained with other \textit{vtkMRMLTransformNode} objects and \textit{vtkMRMLModelNode} objects. This referencing mechanism enables the construction of kinematic trees within the Slicer scene. Based on this mechanism, the kinematics manager is implemented to handle the transformation between robot components, as illustrated in Fig. \ref{fig:SlicerCR_framework}.

Continuum robots typically comprise both rigid bodies, such as actuation platforms or end-effectors, and continuum structures. For rigid-rigid connection,  conventional URDF element \texttt{<Joint>} is still used to specify the connection type. However, continuum robots introduce two additional categories of kinematic relationships:
\begin{enumerate}[label=(\alph*)]
    \item the connection between a rigid component and a continuum segment, and
    \item the connection between two adjacent continuum segments.
\end{enumerate}

For case (a), SlicerCR continues to use  \texttt{<Joint>} to connect a parent rigid link to a child continuum segment (or vice versa). 
The kinematics manager treats the origin and endpoint of each \texttt{<segment>} as rigid bodies while using the joint values  and hierarchy information, which describes parent and child dependency, to calculate the rigid body transforms. Since the transforms of SPs and vertebrae are known from the continuum segment constructor (Sec. \ref{SP constrcution}), the manager readily applies them to form the kinematics tree.

Case (b), involving continuum–to-continuum connections, is handled differently. Each \texttt{<segment>} already contains explicitly defined SPs, which encode its geometry and implicitly capture its internal kinematic propagation. Thus, an additional joint is unnecessary. Instead, the coordinate frame at the last centerline SP of the parent segment is used as the default reference frame for the child segment. The parent segment is specified by \texttt{<parent>} and the transform of the endpoint is obtained from the continuum segment constructor. The transform of the endpoint is subsequently used in constructing the kinematic chain. While the connection planes of two consecutive segments are parallel to each other by default, the attribute \texttt{<origin>} can further specify spatial offset between two segments.

\subsubsection{SlicerCR Parameter Nodes} A parameter node is a special MRML node derived from \textit{vtkMRMLScriptedModuleNode} that stores user-defined parameters. Hence, it can be used as persistent storage for a module's state. Three key parameter nodes are created to access and manage the robot information:
\begin{itemize}
    \item \textit{RobotNode}: Acts as a central registry for all loaded robots
and stores robot names and file addresses of extended URDF files.
    \item \textit{RobotDescriptionNode}: Stores static, descriptive information about the robot such as joint names, segment names that do not change during operation.
    \item \textit{RobotStateNode}: Stores dynamic, changing robot state (i.e., robot joint values and SPs) information that updates during robot operation. It is the key node for real-time updates, tracking the robot’s state changes and being responsible for event triggering, such as rendering updates and customized callback functions.
\end{itemize}

The frequency of visualization updates is determined by the user's implementation, as updates are triggered dynamically when new joint values or SPs are provided. Consequently,  no redundant computation is performed for robot rendering if the robot remains static. This event-driven design helps to reduce unnecessary processing and improve the overall efficiency of the framework.

\subsection{Communication Module} \label{Comm Module}
SlicerCR provides a built-in  communication module to offer a user-friendly code basis that enables rapid development with minimal effort and low learning curve. It supports three main communication protocols: serial communication, UDP, and TCP/IP.

In continuum robot systems, serial communication is typically used for device-to-device communication, such as sending control commands and receiving real-time feedback (motor readings, encoder values, and sensor data). For more advanced needs, UDP and TCP/IP provide higher reliability and greater bandwidth, making them well-suited for tasks such as coordinating control of multiple robots and streaming live images.

While robust middleware like OpenIGTLink excels at handling multi-modal data streams such as live medical imaging, configuring it solely for basic device actuation can introduce unnecessary overhead. SlicerCR provides its built-in communication module to ensure the framework functions as a standalone, zero-dependency ecosystem. By providing lightweight, out-of-the-box Serial, UDP, and TCP/IP interfaces, researchers can rapidly connect simple microcontrollers or complex external servers without requiring additional middleware.


\section{Performance Evaluation and Use Cases}

This section evaluates   \changes{the performance of SlicerCR} and showcases the use of SlicerCR across different implementation scenarios, which include continuum-robot-assisted endoscopy and catheter manipulation. To reveal the versatility of the framework, we also extended SlicerCR to robotic catheter navigation. Across all experimentation, the utilized host computer runs 3D Slicer 5.6.2 on Windows 11 and has an Intel Core i7-12700H Processor, 16 GB DDR5 RAM, and an NVIDIA GeForce RTX 3060 Laptop GPU. 

\subsection{Performance Evaluation}\label{Evaluation of rendering}

\changes{The evaluation addresses three questions: 1) how accurately SlicerCR represents complex backbone shapes from a finite number of SPs, 2) how efficiently it visualizes diverse continuum robots, and 3) whether its communication module supports real-time control.}

\subsubsection{\changes{Shape Representation Accuracy}}
\changes{The representation accuracy was evaluated on complex shapes. First, 150 random 3D shapes of a 200~mm continuum robot backbone were generated. Each shape was defined by two curvature components, $\kappa_1(s)$ and $\kappa_2(s)$, which describe bending in two mutually perpendicular directions normal to the tangent. Each component was a clamped cubic B-spline with 4, 8, or 16 control points drawn uniformly from $[-1,1]$, yielding complexity levels 1--3 with 50 shapes each. Four control points, the minimum for a cubic B-spline, yield a single cubic curvature profile that covers constant and smoothly varying curvature, while doubling them to 8 and 16 adds more curvature variations along the backbone. As shown in Fig.~\ref{fig:performance_evaluation_v2}(a), level 1 produces smooth curves, whereas levels 2 and 3 exhibit increasingly frequent changes in curvature. Details of the shape construction are provided in Section~S1 of the supplementary material. From each shape, 10--50 SPs equally spaced in arc length were sampled, and the backbone rendered from them was compared with the true geometry. The error of each shape was defined as the mean deviation $e = \frac{1}{L}\int_{0}^{L} \min_{u} \lVert \mathbf{p}(s) - \hat{\mathbf{p}}(u) \rVert \, ds$, where $L$ is the backbone length, $\mathbf{p}(s)$ is the true backbone, and $\hat{\mathbf{p}}(u)$ is the backbone rendered from the SPs. }

\changes{As shown in Fig.~\ref{fig:performance_evaluation_v2}(b), the error increased with shape complexity and decreased rapidly with the number of SPs. With 10 SPs, the median errors were 0.023, 0.105, and 0.307~mm for levels 1--3, respectively. Doubling the SPs to 20 reduced the errors by more than an order of magnitude to below 0.014~mm, and with 50 SPs, they fell below 0.001~mm. Hence, SlicerCR reproduces complex 3D backbone shapes with sub-millimeter accuracy from as few as 10 SPs, and more SPs can be supplied when higher fidelity is required.}

\subsubsection{\changes{Visualization Diversity and Performance}}
\changes{Eight representative continuum robots were selected to evaluate the visualization performance (Fig.~\ref{fig:performance_evaluation_v2}(c)).}
The example robots span diverse configurations and contain \red{different numbers of} rigid bodies (e.g., links and vertebrae) and continuum structures (e.g., backbone and tendons), which are denoted as rendering units. \changes{The number of rendering units of each robot is reported in ascending order in Fig.~\ref{fig:performance_evaluation_v2}(d).}

\changes{Because SP generation varies across implementations, the SPs of each robot were generated by its own kinematic model: the piecewise constant curvature model \cite{webster2010design} for the TDR, CM, CTR, NCTR, and SC, the nonholonomic bevel-tip model \cite{webster2006nonholonomic} for the SN, the closed-form model of \cite{azizkhani2025dynamic} for the PSA, and the joint-driven chain of rigid units for the SpiRob. More details can be found in Section~S4 of the supplementary material.}



Since SlicerCR updates robot visualization after receiving joint values and SPs,  the overall process consists of two steps:
\begin{enumerate}[label=(\alph*)]
    \item joint values (if applicable) and SP computation, implemented by the user in robot modeling  
    \item  robot visualization, executed within the visualization module.
\end{enumerate}

\changes{Accordingly, two statistics are reported: the processing time of the visualization module (Fig.~\ref{fig:performance_evaluation_v2}(e)), defined as the duration from receiving joint values and SPs to updating MRML nodes, and the update rate including both stages (Fig.~\ref{fig:performance_evaluation_v2}(f)), referred to as the model-to-scene update rate, i.e., the rate at which the robot shape is computed by the kinematics or mechanics model and updated in the 3D Slicer scene.}

The results indicate that robots with fewer rendering units achieve shorter processing time, with SN exhibiting the lowest average time of $4.68 \pm 1.67$ ms and NCTR showing the highest average time of $19.55 \pm 4.04$ ms. In general, the update rate demonstrates an overall decreasing trend as the number of rendering units increases while exhibiting mild inconsistency across certain robot configurations. Specifically, the last three robots SpiRob, PSA, and NCTR show an increase in update rate, with SpiRob having the lowest update rate at 36.80 $\pm$ 7.12 Hz. This inconsistency arises from differences in kinematic characteristics and SP computation schemes, such as SpiRob’s need for additional joint angles to position its units.   Notably, the first four robots, SN, SC, CTR, and TDR, represent the major continuum robot types used in MIS and exhibit update rates ranging from approximately 67 Hz to 92 Hz. Overall, the update rates exceeding 30 Hz remain sufficient for major medical scenarios \cite{gomez2022pretus}.  


The results are instructive as one may trade off the accuracy of representing the delicate structures for a higher update rate.  Additionally, testing across widely representative continuum robots supports that SlicerCR has great potential for more versatile implementations.
\subsubsection{\changes{Communication Latency and Control Frequency}}
\changes{In closed-loop operation, each control cycle also exchanges commands, feedback, and possibly images with external devices through the communication module. The round-trip latency was therefore measured for serial, UDP, and TCP/IP interfaces with text and image payloads (Section~S2 and Table~S1 of the supplementary material). The achievable control frequency was conservatively estimated by adding the round-trip latencies of all messages in a cycle to the model-to-scene update period (Section~S3 and Table~S2 of the supplementary material). For text payloads, the control frequency remained close to the model-to-scene update rate over UDP and TCP/IP (35.92--88.58~Hz) and reached 26.84--77.46~Hz over serial links at 115,200 and 2,000,000~baud, while streaming 128--512~KB images over TCP/IP from a laptop sustained 29.57--76.05~Hz. These rates are adequate for the role of SlicerCR as a high-level spatial and kinematic control hub (Section~\ref{overall architecture}).}

\subsection{Use Case 1: Endoscopy and Environmental Reconstruction}

\begin{figure}[t]
\centering 
\includegraphics[width=\columnwidth]{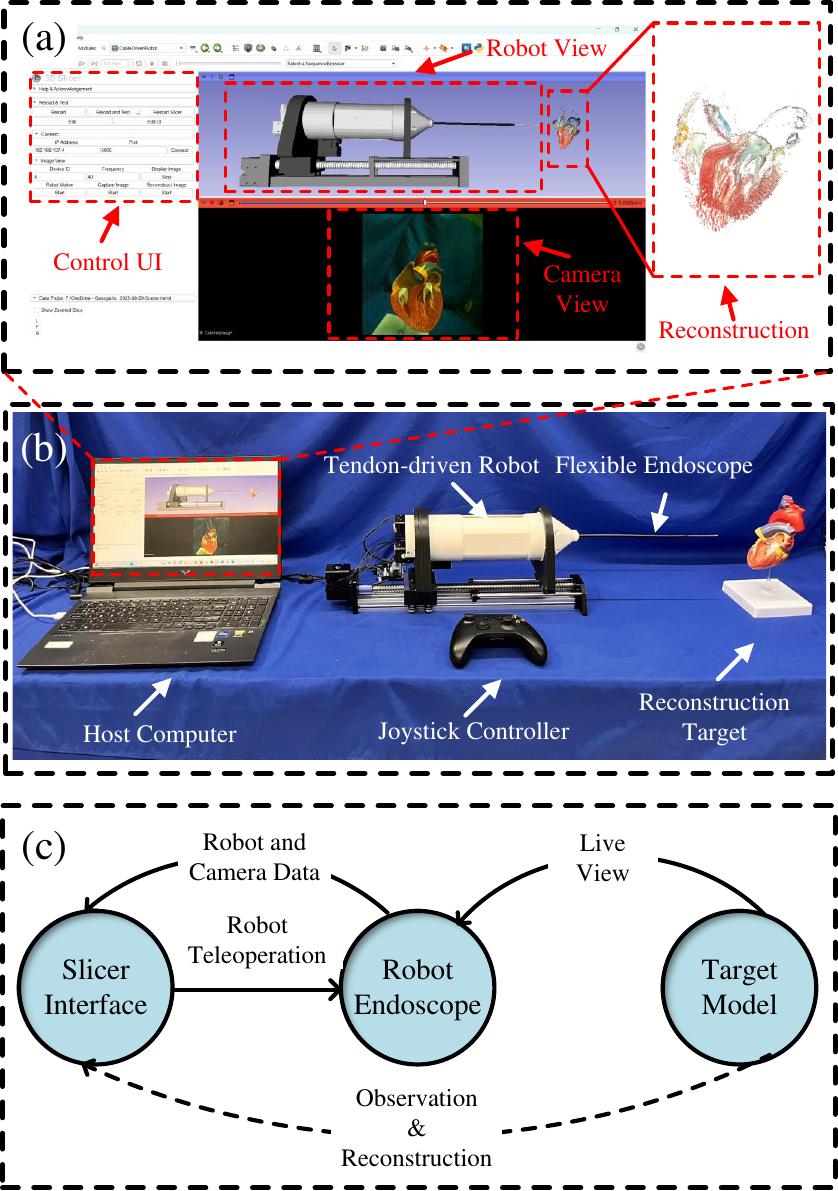}
\caption{Use case of endoscopy and environmental reconstruction. (a) SlicerCR visualizes the robot and reconstruction result (top) with real-time camera images (bottom).
(b) The experimental setup of the platform. (c) Operation workflow of the endoscopy system.}\label{fig:reconstruction_exp}
\end{figure}

In procedures such as ventriculoscopy, cystoscopy, and laparoscopy \cite{alkatout2021development}, endoscopes are indispensable for providing real-time visual feedback, enhancing situational awareness, and improving the efficiency of surgical interventions. Flexible endoscopes \cite{gaab2013instrumentation}, in particular, offer improved dexterity and steerability, making them well suited for navigating confined environments. 

To validate the integration capability of SlicerCR, we implemented a 3D reconstruction pipeline using a flexible endoscope that was built on a two-segment TDR with four DOFs: insertion, axial rotation, and two bending DOFs. A needle-shaped RGB camera (400×400 pixels, 30 FPS) was attached at the distal tip to capture intraoperative images. This use case reflects anatomical reconstruction scenarios using endoscopes where three-dimensional models of organs, cavities, or lesions are of interest \cite{yang20243d}.

The experimental setup is shown in Fig.~\ref{fig:reconstruction_exp}(a) and (b). The system workflow in Fig.~\ref{fig:reconstruction_exp}(c) illustrates how SlicerCR enables robot teleoperation and real-time endoscopic visualization. Robot control was executed on a server laptop running Ubuntu 22.04 with an Intel Core i7-12700H CPU and an NVIDIA RTX 3060 GPU, which handled joystick commands and motor actuation. This control computer communicated with the Slicer host laptop via Ethernet using the TCP/IP communication interface described in Section~\ref{Comm Module}. Transmitted data included motor states, captured RGB images, and reconstructed point clouds. In addition,  SlicerCR also provided real-time visualization of the robot with the TDR kinematics obtained using the modal-based method obtained from  \cite{chen2021modal}.  

Back-end reconstruction was performed on the server laptop using the Segment Anything Model (SAM)  \cite{kirillov2023segment} followed by the COLMAP structure-from-motion pipeline \cite{schonberger2016structure}. Upon completion, the resulting 3D model was transmitted back to Slicer for visualization and navigation, demonstrating the bidirectional data flow enabled by the communication module. \changes{Reconstruction accuracy was evaluated against a ground-truth mesh of the heart model acquired with a handheld 3D scanner (Artec Leo, Artec 3D, Luxembourg; 0.1~mm point accuracy). After alignment using the Iterative Closest Point (ICP) algorithm~\cite{besl1992method}, the distance from each reconstructed point to its closest point on the mesh was computed, resulting in a mean error of 1.73 $\pm$ 1.24~mm.}

During image acquisition, SlicerCR provided direct inference of the camera viewpoint from the real-time endoscope motion in conjunction with synchronized image feedback. This integrated visualization establishes a coherent spatial relationship between the endoscope and anatomical scene throughout the reconstruction process. After reconstruction, SlicerCR further allowed the reconstructed model to be inspected within the same scene as the robot, facilitating informed decisions for subsequent manipulation. Such unified visualization and data integration are particularly valuable in endoscopic procedures, where maintaining spatial awareness and consistent viewpoint interpretation is critical. This use case demonstrates how SlicerCR functions as a unified platform that bridges robot kinematics, live imaging, and reconstructed anatomy, supporting informed navigation and interaction without introducing additional visualization pipelines.

\subsection{Use Case 2: Robotic Catheter Manipulation and Training}  

Catheter-assisted surgeries such as cardiology \cite{ali2016steerable}, neurosurgery \cite{zheng2022minimally}, and endovascular intervention \cite{belikov2024evolution} require surgeons to skillfully manipulate catheters within delicate anatomical structures. Achieving such proficiency demands extensive  hands-on training, yet resources for making vivid illustrations and opportunities for   repeatable practice on patients are inherently limited. The SlicerCR architecture can readily assist the healthcare professionals in preparing dedicated teaching and training simulation software, efficiently addressing the challenge.   

\begin{figure}[t]
\centering 
\includegraphics[width=\columnwidth]{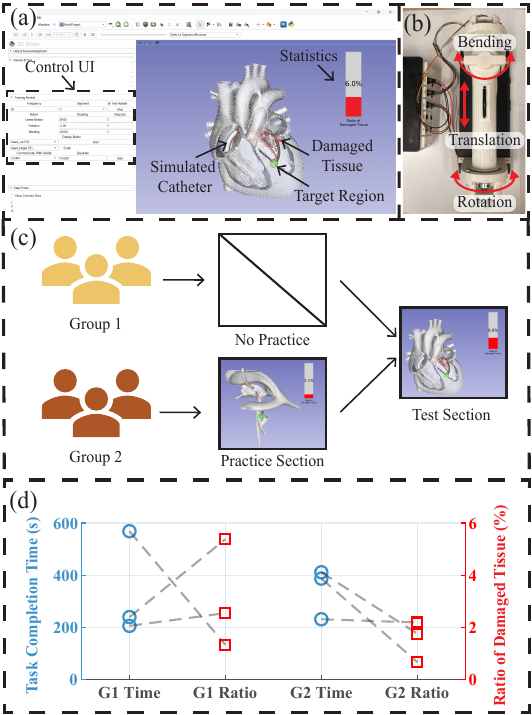}
\caption{Training module of catheter manipulation. (a) The interface of the training module. (b) A 3-DOF electronic handle that controls the simulated catheter. (c) The workflow of  the participant-based benchtop evaluation which separates the participants into two groups (with or without practice) and compares their \red{performance.} (d) Statistics of user performance.    }\label{fig:setup of training module}
\end{figure}

Built on SlicerCR, a catheter manipulation training module was developed and is shown in Fig. \ref{fig:setup of training module}. The training module connected with a custom-designed catheter control  handle through serial communication. The handle was developed to
mimic the operation of a standard commercial catheter and
incorporates three potentiometers to measure the motion of a catheter, including linear motion, rotation, and tip bending. The SlicerCR simulation interface receives the \red{readings} from the potentiometers and \red{uses them} as input for simulated catheter operations. 

A participant-based benchtop evaluation was conducted to evaluate the effectiveness of the training module in enhancing the participants' manipulation skills. As shown in the Fig. \ref{fig:setup of training module}(a), the module uses white points to represent untouched tissue and red points to  denote the damaged tissue  when the simulated catheter tip is penetrating into the heart model. This interaction is achieved through the same collision checking method detailed in Sec. \ref{use case: navigation}.   A statistic bar shows the ratio of the damaged tissue with respect to the overall tissue. The task was to manipulate the catheter to the target region located within the left ventricle.   The task completion time and ratio of tissue damage were recorded.


Six students with limited prior experience in catheter manipulation and the SlicerCR interface were recruited for the evaluation. The participants were divided into two groups: Group 1 (G1) proceeded directly to the test task, whereas Group 2 (G2) first completed a practice session before performing the test. In the practice session, participants were instructed to navigate the catheter to a target region beneath a brain ventricle model. In the test session, the brain ventricle model was replaced with a heart model to reduce the potential advantage associated with prior familiarity with the practice scenario. This design also allowed a preliminary assessment of whether the acquired catheter manipulation skills could transfer across different anatomical environments.
In this study, no  biological samples, identifiable personal information, or subjective data were collected and only task-level technical performance metrics were recorded. Accordingly, the experiment was treated as a technical system evaluation for which Institutional Review Board approval was not obtained.

The result is presented in Fig. \ref{fig:setup of training module}(d), where each paired completion time and damage ratio represent a specific participant. The average task completion time of G1 is 337.51 $\pm$ 200.77 s and is \red{a little shorter than} G2's 342.68 $\pm$ 97.94 s, while the average ratio of damaged tissue is 3.08\% $\pm$ 2.08\% and 1.53\% $\pm$ 0.78\% for G1 and G2, respectively. 
Although the two groups showed comparable task completion times, G2 exhibited a lower average tissue-damage ratio. These preliminary results suggest that prior practice may help participants improve tissue preservation without increasing task completion time. \changes{Given the small sample size of three participants per group, these results do not support statistical conclusions, and a study with a larger cohort may further help to confirm the training effect.} 



This use case suggests that SlicerCR can support applications beyond robot visualization and control. Although the demonstrated training module is a simplified prototype, it indicates the potential of SlicerCR as a flexible platform for simulating clinical procedures involving continuum medical instruments, such as catheters, guidewires, and ureteroscopes. The framework may be extended to a variety of clinical training scenarios, including catheter navigation, endoscopic targeting, safe tool manipulation, and other continuum-device-assisted interventions.

\begin{figure}[t]
\centering 
\includegraphics[width=\columnwidth]{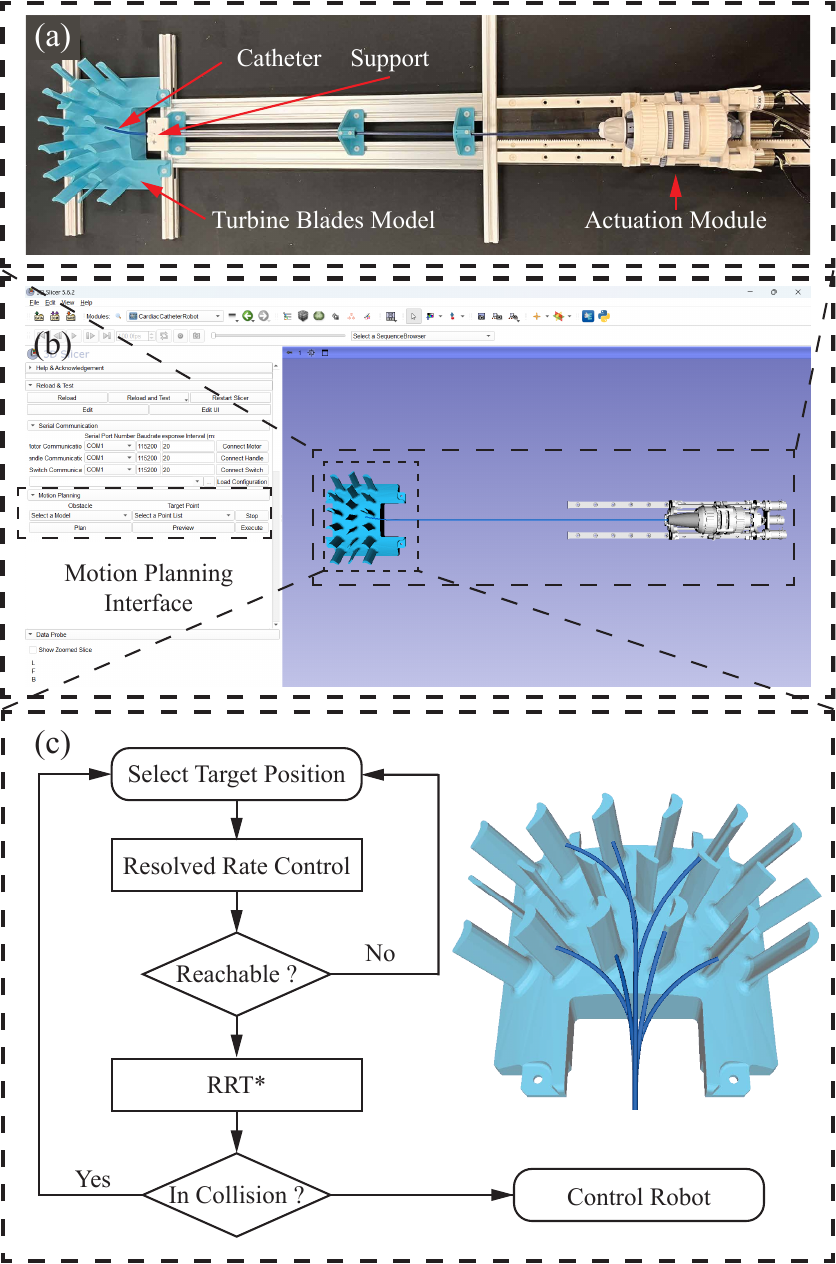}
\caption{Catheter robot navigation system. (a) The 3-DOF catheter robot is guided through a turbine blades model. (b) The navigation module built on SlicerCR enables motion planning and control for the catheter robot. (c) Workflow of the navigation module. 
}\label{fig:catheter_robot_on_turbine}
\end{figure}

\subsection{Applications Beyond  Medical Domain} \label{use case: navigation}

Continuum robots, with their high flexibility and adaptability, hold significant potential for navigation in confined industrial environments.
To demonstrate that SlicerCR can readily support the development of navigation frameworks under these non-medical scenarios, we implemented motion planning and control algorithms for a 3-DOF catheter robot to navigate it through a simulated turbine environment. This example also provided a comprehensive workflow that starts with continuum robot modeling, motion planning, and system-level evaluation under the proposed SlicerCR framework.

The robot setup is shown in \red{Fig.~\ref{fig:catheter_robot_on_turbine}(a)}, where the actuation module connects with a commercial catheter and controls linear motion, axial rotation, and bending DOF. The bending section of the catheter has a length of 89 mm and extrudes from a 3D-printed support fixture, with the starting point of the bending section aligned to the support’s wall.
A turbine model is imported into Slicer and positioned relative to the support, ensuring that the initial spatial relationship between the catheter and turbine is known.  The robot actuation vector is defined as  $\mathbf{q}=\left[q_{\mathrm{LM}}, q_{\mathrm{Rot}}, q_{\text {Bend}}\right]^{\top}$, which contains linear motion $q_{\text{LM}}$, axial rotation $q_{\text{Rot}}$, and bending $q_{\text{Bend}}$ parameters.  The kinematics of the bending section were calibrated following the modal-based approach described by \cite{chen2021modal}, yielding the configuration model:

\begin{equation}
  \mathbf{\theta}\left(s_{0:N} ; q_{\text {Bend }}\right)=\mathbf{\Omega}(s_{0:N}) \mathbf{A} \mathbf{\gamma}\left(q_{\text {Bend }}\right), 
\end{equation} 
where ${\mathbf{\Omega}(s_{0:N})}$ captures spatial basis terms defined over $N+1$ arc-length samples $s_i,\,i=0,1,\dots,N$ and it encodes how mode shapes vary along the backbone. Vector $\mathbf{\gamma}$ has the basis terms built from input actuation $q_{Bend}$ and $\mathbf{A}$  is the coefficient matrix that maps actuation to configuration shape. Setting the starting point of the bending section as the origin and denoting it as $s_0=0$, the backbone centerline is obtained via arc-length integration 

\begin{equation}
\label{eq:backbone_centerline}
x(s)=\int_0^s \cos (\theta(\sigma)) \mathrm{d} \sigma,\,  z(s)=\int_0^s \sin (\theta(\sigma)) \mathrm{d} \sigma, \,
y(s)=0.
\end{equation}
The global transform further applies translation and rotation:

\begin{equation}
\label{eq:global_transform}
\begin{aligned}
& \bar{x}(s)=x(s) \cos \left(q_{\mathrm{Rot}}\right), \\
& \bar{y}(s)=x(s) \sin \left(q_{\mathrm{Rot}}\right), \\
& \bar{z}(s)=z(s)+q_{\mathrm{LM}}.
\end{aligned}
\end{equation}

The analytic Jacobian of the catheter tip is given by
\begin{equation}
\mathbf{J}(q)=
\begin{bmatrix}
0 & - x\left(L\right)\sin \left(q_{\text {Rot}}\right)&\int_0^L \frac{\partial \cos \theta}{\partial q_{\mathrm{Bend}}} \mathrm{~d} s  \cos \left(q_{\text{Rot}}\right) \\
0 & x\left(L\right) \cos \left(q_{\text {Rot }}\right)  &  \int_0^L \frac{\partial \cos \theta}{\partial q_{\mathrm{Bend}}} \mathrm{~d} s \sin \left(q_{\text{Rot}}\right)\\
1 & 0 & \int_0^L \frac{\partial \sin \theta}{\partial q_{\mathrm{Bend}}} \mathrm{~d} s
\end{bmatrix}.
\end{equation}

Within the navigation module, the turbine model is loaded as a \texttt{vtkMRMLModelNode} for interactive navigation. As illustrated in Fig. \ref{fig:catheter_robot_on_turbine}(c), the user may select a target point on the turbine using a \textit{Markup Fiducial}. This target position is then passed to a resolved-rate controller that computes the required robot configuration using the iterative update rule:

\begin{equation}
    \mathbf{q}_{k+1}=\mathbf{q}_k+\alpha \mathbf{J}\left(\mathbf{q}_k\right)^{+}\left(\mathbf{x}_{\text {goal }}-\mathbf{x}_k\right), \quad \mathbf{x}_k=\operatorname{tip}\left(\mathbf{q}_k\right),
\end{equation}
where $\alpha$ is the step size and $\mathbf{J}^{+}$is the pseudoinverse of the Jacobian. The resulting configuration is subsequently provided to a Rapidly-exploring Random Tree (RRT*) \cite{karaman2011sampling} motion planner. The planner extracts the turbine's \textit{vtkPolyData} from its \texttt{vtkMRMLModelNode} and  transforms its geometry to the local coordinate frame of the bending section by using the transforms stored in \texttt{vtkMRMLTransformNode}. Collision checking is performed by evaluating distances between the catheter centerline and the turbine geometry, ultimately generating a collision-free trajectory. 
Users can preview the motion within SlicerCR and choose to execute or redo the planning.

 Target reaching accuracy was evaluated using an NDI Aurora electromagnetic (EM) tracking system (Northern Digital Inc., Waterloo, ON, Canada) with a 5-DOF EM sensor (610099). The turbine model was registered to the EM tracker using the point-based registration technique \cite{arun1987least}, which yielded a root mean square (RMS) registration error of 1.08 mm. \changes{In each trial, the final catheter-tip position was measured by the EM sensor, and the targeting error was defined as its Euclidean distance to the target selected in SlicerCR.} 
A total of 20 navigation trials were performed with randomly selected target positions within the workspace, yielding an average targeting error of 2.68 $\pm$ 0.51 mm. This error reflects the combined effects of the kinematic model, registration, actuation, and other uncertainties in the open-loop pipeline. Further improvement may be achieved by incorporating tracking feedback to form a closed-loop control scheme \cite{wang2024mr-con}. 
 

Rather than demonstrating superiority over alternative planning or control methods, this result validates the integrated navigation workflow in SlicerCR.
 The interface enables real-time robot visualization and assists the operator in having a comprehensive and intuitive scene understanding, which is vital in controlling continuum robots. The kinematics information can be readily accessed by MRML nodes that \red{benefit} the development of sophisticated algorithms. \red{While not a medical application}, the turbine geometry offers a challenging, highly convoluted structure that provides valuable reference into catheter‑navigation frameworks in MIS. Overall, this nonmedical application demonstrates the  potential of SlicerCR in developing comprehensive catheter navigation systems for versatile research use. 


\section{Discussion}
The SlicerCR architecture establishes a unified platform for continuum robot visualization and control directly within 3D Slicer, bridging the long-standing separation between continuum robot control and image guidance. The extended URDF is developed to model continuously deformable structures, thereby accommodating the major types of continuum robots, while keeping the extensibility to other designs under a consistent schema. This generalization provides a flexible approach of defining robot structure, kinematics, and rendering properties without sacrificing modularity or compatibility with existing Slicer infrastructure.

Combined with rigid body and continuum structure representations, SlicerCR provides a holistic view of the robot's actuation body and continuum effector relative to the anatomy, enhancing human perception of robot states and manipulation. Compared to a simple rendering of SPs, a detailed representation of the continuum effector is essential for presenting the capabilities and motion constraints of the robot. For instance, the CM features dexterous grippers that can clip, the SN possesses non-holonomic constraints visually indicated by its bevel structure, and catheter deflection rigidity can be intuitively embodied using different colors along the tendons.

Experimental evaluations indicate that SlicerCR updates the robot shape in real time, with model-to-scene update rates between 37 and 92 Hz. The integrated communication module supports serial, UDP, and TCP/IP protocols, balancing low-level device control with high-throughput sensor data transfer such as image streaming. Three representative use cases validate the framework’s applicability. 
Together, these results confirm the framework’s robustness, modularity, and capacity to accelerate research and translational efforts in continuum robot systems.

By lowering the entry barrier for continuum-robot research, the framework advances open, reproducible experimentation in image-guided interventions. Nonetheless, several limitations remain. The current SlicerCR emphasizes geometric and kinematic representation but lacks integrated dynamic modeling and physics-based simulation. Real-time communication still depends on single-threaded callbacks and parallel data-stream management is yet to be fully optimized, which may constrain scalability for high-frequency control loops. 

Future work will focus on extending SlicerCR to incorporate continuum-material and deformation properties through the integration of physics engines for accurate modeling.   In addition, establishing standardized interfaces with existing medical imaging toolkits (e.g., OpenIGTLink, PLUS) are beneficial for acquiring medical images. Future development that integrates sophisticated robot motion planning modules will further advance robotic navigation capabilities.  These enhancements aim to evolve SlicerCR into a comprehensive, open-source ecosystem for continuum robot research and image-guided surgical applications.

\section{Conclusion}
This work introduces SlicerCR, a unified architecture that bridges continuum robot visualization and real-time control with 3D Slicer ecosystem. SlicerCR extends the URDF standard to represent structural elements in continuum robots  and utilizes dynamic VTK rendering to support continuously deformable structures. To improve the efficiency of constructing robot structure, a SP coordinate frame construction method and automatic SPs creation mechanism are developed.   Built on top of these, SlicerCR  enables generic representation and visualization of diverse continuum robot designs. Three representative communication protocols are wrapped in communication module for hardware-to-visualization synchronization and control of continuum robots.  Experimental evaluations on its performance show its adequate update frequency in medical procedures while representative use cases under different scenarios demonstrate the efficacy and versatility of SlicerCR in continuum robot implementation. Future work will focus on integrating physics-based simulation and modeling, building modular motion planning extensions, and expanding interoperability with existing medical imaging toolkits. Overall, SlicerCR shows great potential in benefiting translational research and clinical development.


\bibliographystyle{IEEEtran}
\bibliography{bibliography}

@article{hao2024free,
  title={Free-space dynamic modeling of an {MRI}-actuated robotic catheter},
  author={Hao, Ran and Tuna, Eser Erdem and Itsarachaiyot, Yuttana and {\c{C}}avu{\c{s}}o{\u{g}}lu, Murat Cenk},
  journal={IEEE/ASME Trans. Mechatronics},
  volume={30}, number={3}, pages={2144--2154}, year={2025}
}

@article{chen2021modal,
  title={Modal-based kinematics and contact detection of soft robots},
  author={Chen, Yue and Wang, Long and Galloway, Kevin and Godage, Isuru and Simaan, Nabil and Barth, Eric},
  journal={Soft Robot.},
  volume={8}, number={3}, pages={298--309}, year={2021}
}

@article{gunderman2023non,
  title={Non-metallic {MR}-guided concentric tube robot for intracerebral hemorrhage evacuation},
  author={Gunderman, Anthony L. and Sengupta, Saikat and Siampli, Eleni and Sigounas, Dimitri and Kellner, Christopher and Oluigbo, Chima and Sharma, Karun and Godage, Isuru and Cleary, Kevin and Chen, Yue},
  journal={IEEE Trans. Biomed. Eng.},
  volume={70}, number={10}, pages={2895--2904}, year={2023}
}

@article{gunderman2024towards,
  title={Toward {MR}-guided robotic intracerebral hemorrhage evacuation: Aiming device design and ex vivo ovine head trial},
  author={Gunderman, Anthony L. and Sengupta, Saikat and Huang, Zhefeng and Sigounas, Dimitri and Oluigbo, Chima and Godage, Isuru S. and Cleary, Kevin and Chen, Yue},
  journal={IEEE Trans. Med. Robot. Bionics},
  volume={6}, number={2}, pages={577--588}, year={2024}
}

@article{arun1987least,
  title={Least-squares fitting of two {3-D} point sets},
  author={Arun, K. Somani and Huang, Thomas S. and Blostein, Steven D.},
  journal={IEEE Trans. Pattern Anal. Mach. Intell.},
  volume={PAMI-9}, number={5}, pages={698--700}, year={1987}
}

@article{lasso2014plus,
  title={{PLUS}: Open-source toolkit for ultrasound-guided intervention systems},
  author={Lasso, Andras and Heffter, Tamas and Rankin, Adam and Pinter, Csaba and Ungi, Tamas and Fichtinger, Gabor},
  journal={IEEE Trans. Biomed. Eng.},
  volume={61}, number={10}, pages={2527--2537}, year={2014}
}

@article{sahu2024entri,
  title={{ENTRI}: Enhanced navigational toolkit for robotic interventions},
  author={Sahu, Manish and Ishida, Hisashi and Connolly, Laura and Fan, Hongyi and Deguet, Anton and Kazanzides, Peter and Creighton, Francis X. and Taylor, Russell H. and Munawar, Adnan},
  journal={IEEE Trans. Med. Robot. Bionics},
  volume={6}, number={4}, pages={1405--1408}, year={2024}
}

@article{tokuda2009openigtlink,
  title={{OpenIGTLink}: An open network protocol for image-guided therapy environment},
  author={Tokuda, Junichi and Fischer, Gregory S. and Papademetris, Xenophon and Yaniv, Ziv and Ibanez, Luis and Cheng, Patrick and Liu, Haiying and Blevins, Jack and Arata, Jumpei and Golby, Alexandra J. and others},
  journal={Int. J. Med. Robot. Comput. Assist. Surg.},
  volume={5}, number={4}, pages={423--434}, year={2009}
}

@article{connolly2024slicerros2,
  title={{SlicerROS2}: A research and development module for image-guided robotic interventions},
  author={Connolly, Laura and Kumar, Aravind S. and Mehta, Kapi Ketan and Al-Zogbi, Lidia and Kazanzides, Peter and Mousavi, Parvin and Fichtinger, Gabor and Krieger, Axel and Tokuda, Junichi and Taylor, Russell H. and others},
  journal={IEEE Trans. Med. Robot. Bionics},
  volume={6}, number={4}, pages={1334--1344}, year={2024}
}

@article{russo2023continuum,
  title={Continuum robots: An overview},
  author={Russo, Matteo and Sadati, Seyed Mohammad Hadi and Dong, Xin and Mohammad, Abdelkhalick and Walker, Ian D. and Bergeles, Christos and Xu, Kai and Axinte, Dragos A.},
  journal={Adv. Intell. Syst.},
  volume={5}, number={5}, pages={2200367}, year={2023}
}

@article{burgner2015continuum,
  title={Continuum robots for medical applications: A survey},
  author={Burgner-Kahrs, Jessica and Rucker, D. Caleb and Choset, Howie},
  journal={IEEE Trans. Robot.},
  volume={31}, number={6}, pages={1261--1280}, year={2015}
}

@article{kam2015rviz,
  title={{RViz}: A toolkit for real domain data visualization},
  author={Kam, Hyeong Ryeol and Lee, Sung-Ho and Park, Taejung and Kim, Chang-Hun},
  journal={Telecommun. Syst.},
  volume={60}, number={2}, pages={337--345}, year={2015}
}

@article{frank2017ros,
  title={{ROS-IGTL-Bridge}: An open network interface for image-guided therapy using the {ROS} environment},
  author={Frank, Tobias and Krieger, Axel and Leonard, Simon and Patel, Niravkumar A. and Tokuda, Junichi},
  journal={Int. J. Comput. Assist. Radiol. Surg.},
  volume={12}, number={8}, pages={1451--1460}, year={2017}
}

@inproceedings{schonberger2016structure,
  title={Structure-from-motion revisited},
  author={Sch{\"o}nberger, Johannes L. and Frahm, Jan-Michael},
  booktitle={Proc. IEEE Conf. Comput. Vis. Pattern Recognit. (CVPR)},
  pages={4104--4113}, year={2016}
}

@inproceedings{kirillov2023segment,
  title={Segment anything},
  author={Kirillov, Alexander and Mintun, Eric and Ravi, Nikhila and Mao, Hanzi and Rolland, Chloe and Gustafson, Laura and Xiao, Tete and Whitehead, Spencer and Berg, Alexander C. and Lo, Wan-Yen and others},
  booktitle={Proc. IEEE/CVF Int. Conf. Comput. Vis. (ICCV)},
  pages={4015--4026}, year={2023}
}

@inproceedings{besl1992method,
  title={Method for registration of {3-D} shapes},
  author={Besl, Paul J. and McKay, Neil D.},
  booktitle={Proc. SPIE Sensor Fusion IV: Control Paradigms and Data Structures},
  volume={1611}, pages={586--606}, year={1992}
}

@article{gaab2013instrumentation,
  title={Instrumentation: Endoscopes and equipment},
  author={Gaab, Michael R.},
  journal={World Neurosurg.},
  volume={79}, number={2}, pages={S14.e11--S14.e21}, year={2013}
}

@article{alkatout2021development,
  title={The development of laparoscopy---{A} historical overview},
  author={Alkatout, Ibrahim and Mechler, Ulrich and Mettler, Liselotte and Pape, Julian and Maass, Nicolai and Biebl, Matthias and Gitas, Georgios and Lagan{\`a}, Antonio Simone and Freytag, Damaris},
  journal={Front. Surg.},
  volume={8}, pages={799442}, year={2021}
}

@article{ali2016steerable,
  title={Steerable catheters in cardiology: Classifying steerability and assessing future challenges},
  author={Ali, Awaz and Plettenburg, Dick H. and Breedveld, Paul},
  journal={IEEE Trans. Biomed. Eng.},
  volume={63}, number={4}, pages={679--693}, year={2016}
}

@article{dupont2022continuum,
  title={Continuum robots for medical interventions},
  author={Dupont, Pierre E. and Simaan, Nabil and Choset, Howie and Rucker, Caleb},
  journal={Proc. IEEE},
  volume={110}, number={7}, pages={847--870}, year={2022}
}

@article{jianu2024cathsim,
  title={{CathSim}: An open-source simulator for endovascular intervention},
  author={Jianu, Tudor and Huang, Baoru and Vu, Minh Nhat and Abdelaziz, Mohamed E. M. K. and Fichera, Sebastiano and Lee, Chun-Yi and Berthet-Rayne, Pierre and {Rodriguez y Baena}, Ferdinando and Nguyen, Anh},
  journal={IEEE Trans. Med. Robot. Bionics},
  volume={6}, number={3}, pages={971--979}, year={2024}
}

@article{dong2017development,
  title={Development of a slender continuum robotic system for on-wing inspection/repair of gas turbine engines},
  author={Dong, Xin and Axinte, Dragos and Palmer, David and Cobos, Salvador and Raffles, Mark and Rabani, Amir and Kell, James},
  journal={Robot. Comput.-Integr. Manuf.},
  volume={44}, pages={218--229}, year={2017}
}

@inproceedings{graule2021somo,
  title={{SoMo}: Fast and accurate simulations of continuum robots in complex environments},
  author={Graule, Moritz A. and Teeple, Clark B. and McCarthy, Thomas P. and Kim, Grace R. and {St. Louis}, Randall C. and Wood, Robert J.},
  booktitle={Proc. IEEE/RSJ Int. Conf. Intell. Robots Syst. (IROS)},
  pages={3934--3941}, year={2021}
}

@inproceedings{varier2022ambf,
  title={{AMBF-RL}: A real-time simulation based reinforcement learning toolkit for medical robotics},
  author={Varier, Vignesh Manoj and Rajamani, Dhruv Kool and Tavakkolmoghaddam, Farid and Munawar, Adnan and Fischer, Gregory S.},
  booktitle={Proc. Int. Symp. Med. Robot. (ISMR)},
  pages={1--8}, year={2022}
}

@article{wang2025spirobs,
  title={{SpiRobs}: Logarithmic spiral-shaped robots for versatile grasping across scales},
  author={Wang, Zhanchi and Freris, Nikolaos M. and Wei, Xi},
  journal={Device},
  volume={3}, number={4}, pages={100646}, year={2025}
}

@article{amanov2021tendon,
  title={Tendon-driven continuum robots with extensible sections---{A} model-based evaluation of path-following motions},
  author={Amanov, Ernar and Nguyen, Thien-Dang and Burgner-Kahrs, Jessica},
  journal={Int. J. Robot. Res.},
  volume={40}, number={1}, pages={7--23}, year={2021}
}

@article{oliver2021concentric,
  title={Concentric push--pull robots: Planar modeling and design},
  author={Oliver-Butler, Kaitlin and Childs, Jake A. and Daniel, Adam and Rucker, D. Caleb},
  journal={IEEE Trans. Robot.},
  volume={38}, number={2}, pages={1186--1200}, year={2022}
}

@inproceedings{webster2009closed,
  title={Closed-form differential kinematics for concentric-tube continuum robots with application to visual servoing},
  author={Webster III, Robert J. and Swensen, John P. and Romano, Joseph M. and Cowan, Noah J.},
  booktitle={Experimental Robotics: The Eleventh International Symposium},
  publisher={Springer}, address={Berlin, Germany},
  pages={485--494}, year={2009}
}

@article{azizkhani2025dynamic,
  title={Dynamic task space control of redundant pneumatically actuated soft robot},
  author={Azizkhani, Milad and Kousik, Shreyas and Chen, Yue},
  journal={IEEE Robot. Autom. Lett.},
  volume={10}, number={6}, pages={6408--6415}, year={2025}
}

@inproceedings{wang2024mr-con,
  title={{MR}-conditional robotic actuation of concentric tendon-driven cardiac catheters},
  author={Wang, Yifan and Qiu, Zheng and Tokuda, Junichi and Schmidt, Ehud J. and Kolandaivelu, Aravindan and Chen, Yue},
  booktitle={Proc. Int. Symp. Med. Robot. (ISMR)},
  pages={1--7}, year={2024}
}

@article{zheng2022minimally,
  title={Minimally invasive surgery for intracerebral and intraventricular hemorrhage},
  author={Zheng, Zelong and Wang, Qi and Sun, Shujie and Luo, Jinbiao},
  journal={Front. Neurol.},
  volume={13}, pages={755501}, year={2022}
}

@article{belikov2024evolution,
  title={Evolution and current state of robotic catheters for endovascular surgery: A comprehensive review},
  author={Belikov, Nikita V. and Khaydukova, Irina V. and Poludkin, Ilya E. and Borde, Anna S.},
  journal={Eng. Sci. Technol., Int. J.},
  volume={57}, pages={101789}, year={2024}
}

@article{fedorov20123d,
  title={{3D Slicer} as an image computing platform for the {Quantitative Imaging Network}},
  author={Fedorov, Andriy and Beichel, Reinhard and Kalpathy-Cramer, Jayashree and Finet, Julien and Fillion-Robin, Jean-Christophe and Pujol, Sonia and Bauer, Christian and Jennings, Dominique and Fennessy, Fiona and Sonka, Milan and others},
  journal={Magn. Reson. Imag.},
  volume={30}, number={9}, pages={1323--1341}, year={2012}
}

@article{gomez2022pretus,
  title={{PRETUS}: A plug-in based platform for real-time ultrasound imaging research},
  author={Gomez, Alberto and Zimmer, Veronika A. and Wheeler, Gavin and Toussaint, Nicolas and Deng, Shujie and Wright, Robert and Skelton, Emily and Matthew, Jackie and Kainz, Bernhard and Hajnal, Jo and others},
  journal={SoftwareX},
  volume={17}, pages={100959}, year={2022}
}

@article{naughton2021elastica,
  title={Elastica: A compliant mechanics environment for soft robotic control},
  author={Naughton, Noel and Sun, Jiarui and Tekinalp, Arman and Parthasarathy, Tejaswin and Chowdhary, Girish and Gazzola, Mattia},
  journal={IEEE Robot. Autom. Lett.},
  volume={6}, number={2}, pages={3389--3396}, year={2021}
}

@article{saliba2006novel,
  title={Novel robotic catheter remote control system: Feasibility and safety of transseptal puncture and endocardial catheter navigation},
  author={Saliba, Walid and Cummings, Jennifer E. and Oh, Seil and Zhang, Youhua and Mazgalev, Todor N. and Schweikert, Robert A. and Burkhardt, J. David and Natale, Andrea},
  journal={J. Cardiovasc. Electrophysiol.},
  volume={17}, number={10}, pages={1102--1105}, year={2006}
}

@article{kesner2014robotic,
  title={Robotic catheter cardiac ablation combining ultrasound guidance and force control},
  author={Kesner, Samuel B. and Howe, Robert D.},
  journal={Int. J. Robot. Res.},
  volume={33}, number={4}, pages={631--644}, year={2014}
}

@article{webster2010design,
  title={Design and kinematic modeling of constant curvature continuum robots: A review},
  author={Webster III, Robert J. and Jones, Bryan A.},
  journal={Int. J. Robot. Res.},
  volume={29}, number={13}, pages={1661--1683}, year={2010}
}

@article{rucker2010geometrically,
  title={A geometrically exact model for externally loaded concentric-tube continuum robots},
  author={Rucker, D. Caleb and Jones, Bryan A. and Webster III, Robert J.},
  journal={IEEE Trans. Robot.},
  volume={26}, number={5}, pages={769--780}, year={2010}
}

@article{loutfi2020learning,
  title={Learning-based approaches for forward kinematic modeling of continuum manipulators},
  author={Loutfi, I. Mahamat and Boutchouang, A. H. Bouyom and Melingui, A. and Lakhal, O. and Motto, F. Biya and Merzouki, R.},
  journal={IFAC-PapersOnLine},
  volume={53}, number={2}, pages={9899--9904}, year={2020}
}

@article{da2020challenges,
  title={Challenges of continuum robots in clinical context: A review},
  author={da Veiga, Tomas and Chandler, James H. and Lloyd, Peter and Pittiglio, Giovanni and Wilkinson, Nathan J. and Hoshiar, Ali K. and Harris, Russell A. and Valdastri, Pietro},
  journal={Prog. Biomed. Eng.},
  volume={2}, number={3}, pages={032003}, year={2020}
}

@article{schroeder2000visualizing,
  title={Visualizing with {VTK}: A tutorial},
  author={Schroeder, William J. and Avila, Lisa Sobierajski and Hoffman, William},
  journal={IEEE Comput. Graph. Appl.},
  volume={20}, number={5}, pages={20--27}, year={2000}
}

@article{webster2006nonholonomic,
  title={Nonholonomic modeling of needle steering},
  author={Webster III, Robert J. and Kim, Jin Seob and Cowan, Noah J. and Chirikjian, Gregory S. and Okamura, Allison M.},
  journal={Int. J. Robot. Res.},
  volume={25}, number={5--6}, pages={509--525}, year={2006}
}

@article{hu2018steerable,
  title={Steerable catheters for minimally invasive surgery: A review and future directions},
  author={Hu, Xiaohua and Chen, Ang and Luo, Yigang and Zhang, Chris and Zhang, Edwin},
  journal={Comput. Assist. Surg.},
  volume={23}, number={1}, pages={21--41}, year={2018}
}

@article{karaman2011sampling,
  title={Sampling-based algorithms for optimal motion planning},
  author={Karaman, Sertac and Frazzoli, Emilio},
  journal={Int. J. Robot. Res.},
  volume={30}, number={7}, pages={846--894}, year={2011}
}

@article{yang20243d,
  title={{3D} reconstruction from endoscopy images: A survey},
  author={Yang, Zhuoyue and Dai, Ju and Pan, Junjun},
  journal={Comput. Biol. Med.},
  volume={175}, pages={108546}, year={2024}
}

@article{ptaszek2018novel,
  title={Novel automated point collection software facilitates rapid, high-density electroanatomical mapping with multiple catheter types},
  author={Ptaszek, Leon M. and Moon, Boyce and Rozen, Guy and Mahapatra, Srijoy and Mansour, Moussa},
  journal={J. Cardiovasc. Electrophysiol.},
  volume={29}, number={1}, pages={186--195}, year={2018}
}

@article{tovia2017use,
  title={Use of new imaging {CARTO}{\textregistered} segmentation module software to facilitate ablation of ventricular arrhythmias},
  author={Tovia-Brodie, Oholi and Belhassen, Bernard and Glick, Aharon and Shmilovich, Haim and Aviram, Galit and Rosso, Raphael and Michowitz, Yoav},
  journal={J. Cardiovasc. Electrophysiol.},
  volume={28}, number={2}, pages={240--248}, year={2017}
}

@article{hsu2022performance,
  title={Performance and acute procedural outcomes of the {EnSite Precision}{\texttrademark} cardiac mapping system for electrophysiology mapping and ablation procedures: Results from the {EnSite Precision}{\texttrademark} observational study},
  author={Hsu, Jonathan C. and Darden, Douglas and Glover, Benedict M. and Colley III, B. Judson and Steinberg, Christian and Thibault, Bernard and Jewell, Coty and Bernard, Michael and Tabereaux, Paul B. and Siddiqui, Usman and others},
  journal={J. Interv. Card. Electrophysiol.},
  volume={65}, number={1}, pages={141--151}, year={2022}
}

@article{wang2008computation,
  title={Computation of rotation minimizing frames},
  author={Wang, Wenping and J{\"u}ttler, Bert and Zheng, Dayue and Liu, Yang},
  journal={ACM Trans. Graph.},
  volume={27}, number={1}, pages={1--18}, year={2008}
}

@article{zhou2020modeling,
  title={Modeling and optimization analysis of a continuum robot for single-port surgery},
  author={Zhou, Yuanyuan and Li, Jianhua and Guo, Mingquan and Wang, Zhidong and Liu, Hao},
  journal={Robot},
  volume={42}, number={3}, pages={316--324}, year={2020}
}

@article{ma2025magnetic,
  title={Magnetic continuum robot for intelligent manipulation in medical applications},
  author={Ma, Yuanbiao and An, Xuanyu and Yang, Qijun and Cai, Mingxue and Tang, Zhiqiang and Chang, Jinke and Iacovacci, Veronica and Xu, Tiantian and Zhang, Li and Wang, Qianqian},
  journal={SmartBot},
  volume={1}, number={2}, pages={e12011}, year={2025}
}

\clearpage


\section*{Supplementary material}

# Supplementary Material for “SlicerCR: Open-Source Continuum Robot Visualization and Control Architecture in 3D Slicer”

## S1 Representation Accuracy on Random 3D Shapes

To evaluate how accurately SlicerCR represents general deformations (Section III-A1 of the manuscript), random 3D backbone shapes with continuously varying curvature were generated, SPs were sampled from each shape, and the backbone rendered by SlicerCR from these SPs was compared with the true one. This section describes how the shapes were generated (Section S1.1) and how the error was evaluated (Section S1.2).

### S1.1 Random Shape Generation

The backbone $\mathbf{p}(s)$, $s \in [0, L]$, carries a rotation-minimizing frame $\{\mathbf{T}, \mathbf{M}_1, \mathbf{M}_2\}$, where $\mathbf{T}$ is the unit tangent. Its bending is described by two curvature components, $\kappa_1(s)$ and $\kappa_2(s)$, toward $\mathbf{M}_1$ and $\mathbf{M}_2$:

$$\mathbf{p}' = \mathbf{T}, \quad \mathbf{T}' = \kappa_1 \mathbf{M}_1 + \kappa_2 \mathbf{M}_2, \quad \mathbf{M}_1' = -\kappa_1 \mathbf{T}, \quad \mathbf{M}_2' = -\kappa_2 \mathbf{T}, \tag{S1}$$

where $(\cdot)'$ denotes $\mathrm{d}/\mathrm{d}s$. Constant $\kappa_1$ and $\kappa_2$ yield a circular arc, i.e., a piecewise constant curvature (PCC) segment, whereas varying ones change both the magnitude and the direction of bending, producing general 3D shapes.

Each component is a clamped cubic B-spline over the normalized arc length $t = s/L$,

$$\kappa_j(t) = A \sum_{i=0}^{n-1} c_{j,i} \, N_{i,3}(t), \qquad j = 1, 2, \tag{S2}$$

where $N_{i,3}$ are the basis functions on a clamped uniform knot vector, $c_{j,i} \sim \mathcal{U}(-1, 1)$ are the $n$ control points, and $A$ is a scale factor. Each control point sets the curvature locally, so $n$ sets the shape complexity. Since a cubic B-spline requires at least four control points [1], level 1 uses $n = 4$, for which the B-spline reduces to a single cubic polynomial in $t$. Such a low-order polynomial curvature describes constant and smoothly varying curvature, as adopted in the modeling of soft robots [2]. Levels 2 and 3 double $n$ to 8 and 16, which divides the curvature profile into 5 and 13 cubic pieces and introduces more curvature variations along the backbone. The scale factor

$$A = \frac{a \, \kappa_{\max}}{\max_t \sqrt{\tilde{\kappa}_1^2(t) + \tilde{\kappa}_2^2(t)}}, \qquad a \sim \mathcal{U}(0.5, 1), \qquad \kappa_{\max} = 1/R_{\min}, \tag{S3}$$

where $\tilde{\kappa}_j$ is (S2) with $A = 1$, bounds the tightest bend of every shape to 50–100% of the curvature limit. Finally, (S1) is integrated from the origin along the $z$-axis (Algorithm S1).

### S1.2 Evaluation Setup

- **Shapes:** $L = 200$ mm, $R_{\min} = 20$ mm, 50 shapes per level with a fixed random seed, and $m = 4001$ grid points.
- **SPs:** $N = 10$, 20, 30, 40, and 50, equally spaced in arc length and passed to the curve fitting of SlicerCR.

- **Error:** the mean deviation of the true backbone from the rendered backbone $\hat{\mathbf{p}}(u)$, $u \in [0, 1]$,

$$e = \frac{1}{L} \int_0^L \min_u \|\mathbf{p}(s) - \hat{\mathbf{p}}(u)\| \, \mathrm{d}s \approx \frac{1}{m} \sum_{k=0}^{m-1} \min_u \|\mathbf{p}_k - \hat{\mathbf{p}}(u)\| \,, \tag{S4}$$

  where the inner minimization is initialized on a dense grid of $u$ and refined by Newton's method.

- **Statistics:** median and interquartile range of $e$ over the 50 shapes of each level, as in Fig. 5(b) of the manuscript.

**Algorithm S1** Generation of a random 3D backbone shape

**Require:** length $L$, number of control points $n$, curvature limit $\kappa_{\max}$, grid size $m$<br>
**Ensure:** backbone points $\mathbf{p}_k$ and frames $(\mathbf{T}_k, \mathbf{M}_{1,k}, \mathbf{M}_{2,k})$, $k = 0, \ldots, m-1$<br>
$c_{1,i}, c_{2,i} \sim \mathcal{U}(-1, 1)$, $i = 0, \ldots, n-1$ $\triangleright$ control points<br>
$\tilde{\kappa}_j(t) \leftarrow \sum_i c_{j,i} N_{i,3}(t)$, $j = 1, 2$ $\triangleright$ clamped cubic B-splines<br>
$a \sim \mathcal{U}(0.5, 1)$; compute $A$ by (S3); $\kappa_j(s) \leftarrow A \, \tilde{\kappa}_j(s/L)$<br>
$\mathbf{p}_0 \leftarrow \mathbf{0}$, $\mathbf{T}_0 \leftarrow \mathbf{e}_z$, $\mathbf{M}_{1,0} \leftarrow \mathbf{e}_x$, $\mathbf{M}_{2,0} \leftarrow \mathbf{e}_y$, $h \leftarrow L/(m-1)$<br>
**for** $k = 0, \ldots, m-2$ **do**<br>
$\quad$ advance $(\mathbf{p}, \mathbf{T}, \mathbf{M}_1, \mathbf{M}_2)$ from $s_k$ to $s_k + h$ by RK4 on (S1)<br>
$\quad$ re-orthonormalize $(\mathbf{T}_{k+1}, \mathbf{M}_{1,k+1}, \mathbf{M}_{2,k+1})$<br>
**end for**

# S2 Communication Latency

The round-trip latency of the three protocols of the communication module (Section II-C of the manuscript) was measured with the following setup; the results are listed in Table S1.

- **Serial:** Arduino MEGA 2560 R3 (Arduino S.r.l., Monza, Italy) at 9,600, 115,200, and 2,000,000 baud.

- **UDP and TCP/IP:** Raspberry Pi B+ (Raspberry Pi Holdings plc, Cambridge, UK) and a laptop with an Intel Core i7-11850H processor.

- **Text payloads:** 10, 50, and 100 bytes, representing control commands, device states, and sensor messages; 10,000 trials each.

- **Image payloads:** 128, 256, and 512 KB over TCP/IP, representing image transfers such as the endoscopic images of Use Case 1 [3]; 1,000 trials each. Serial and UDP are not used for images in SlicerCR.

- **Metric:** time from message transmission by the SlicerCR host to receipt of the response, mean $\pm$ SD.

Table S1: Round-Trip Latency (ms) for Different Communication Interfaces and Payload Sizes

| **Data Type** | **Size** | **Serial Communication (Baud Rate)*** | | | **UDP** | | **TCP/IP** | |
|---|---|---|---|---|---|---|---|---|
| | | 9,600 | 115,200 | 2,000,000 | Raspberry Pi | Laptop | Raspberry Pi | Laptop |
| Text | 10 bytes | 12.29±0.25 | 2.05±0.20 | 2.04±0.21 | 0.81±0.34 | 0.42±0.25 | 0.74±0.32 | 0.51±0.29 |
| | 50 bytes | 53.25±0.25 | 6.14±0.22 | 2.16±0.45 | 0.80±0.32 | 0.43±0.23 | 0.76±0.32 | 0.51±0.24 |
| | 100 bytes | 106.48±0.26 | 10.23±0.23 | 3.44±0.58 | 0.81±0.32 | 0.42±0.23 | 0.76±0.32 | 0.52±0.42 |
| Image | 128 KB | – | – | – | – | – | 13.90±1.45 | 2.28±0.64 |
| | 256 KB | – | – | – | – | – | 26.52±2.51 | 3.93±0.40 |
| | 512 KB | – | – | – | – | – | 51.85±4.02 | 6.79±0.51 |

*Serial communication was tested with an Arduino MEGA 2560 R3.

# S3 Achievable Control Frequency

In the current implementation, robot updates and communication callbacks are processed sequentially on the main thread of 3D Slicer. The achievable control frequency is conservatively estimated as

$$f_{\text{ctrl}} = \frac{1}{1/f_{\text{update}} + \sum_j t_{\text{RTT},j}}, \tag{S5}$$

where $f_{\text{update}}$ is the model-to-scene update rate and $t_{\text{RTT},j}$ is the mean round-trip latency of message $j$ in a control cycle. The results are listed in Table S2.

- **Update rate:** $f_{\text{update}} = 37$ and 92 Hz, the slowest and fastest robots in Fig. 5(f) of the manuscript.
- **Round-trip latency:** each cell assumes a single message per cycle and uses the latency of the corresponding cell of Table S1.

Table S2: Estimated Achievable Control Frequency (Hz) for Different Communication Interfaces and Payload Sizes, Given as the Range for Model-to-Scene Update Rates of 37 Hz to 92 Hz

| **Data Type** | **Size** | **Serial Communication (Baud Rate)*** | | | **UDP** | | **TCP/IP** | |
|---|---|---|---|---|---|---|---|---|
| | | 9,600 | 115,200 | 2,000,000 | Raspberry Pi | Laptop | Raspberry Pi | Laptop |
| Text | 10 bytes | 25.43–43.18 | 34.39–77.40 | 34.40–77.46 | 35.92–85.62 | 36.43–88.58 | 36.01–86.14 | 36.31–87.88 |
| | 50 bytes | 12.46–15.60 | 30.15–58.79 | 34.26–76.75 | 35.94–85.69 | 36.42–88.50 | 35.99–85.99 | 36.31–87.88 |
| | 100 bytes | 7.49–8.52 | 26.84–47.39 | 32.82–69.88 | 35.92–85.62 | 36.43–88.58 | 35.99–85.99 | 36.30–87.80 |
| Image | 128 KB | – | – | – | – | – | 24.43–40.37 | 34.12–76.05 |
| | 256 KB | – | – | – | – | – | 18.68–26.75 | 32.30–67.57 |
| | 512 KB | – | – | – | – | – | 12.68–15.94 | 29.57–56.63 |

*Serial communication was tested with an Arduino MEGA 2560 R3.

# S4 SP Generation of the Example Robots

The SPs of the eight robots in Fig. 5(c) of the manuscript were generated by the kinematic model of each robot, as implemented in the `UsageTemplate` module of the SlicerCR repository (Table S3). At every update, a new set of SPs (and joint values, if any) was computed and passed to SlicerCR.

- **PCC (TDR, CM, CTR, NCTR, and SC):** a segment of length $\ell$ with curvature $\kappa$, bending in the plane at angle $\phi$ about the $z$-axis, has the SPs

$$\mathbf{p}_i = \mathbf{R}_z(\phi) \begin{bmatrix} (1 - \cos \kappa s_i)/\kappa & 0 & \sin(\kappa s_i)/\kappa \end{bmatrix}^\top, \qquad s_i = \frac{i\,\ell}{N-1}, \quad i = 0, \ldots, N-1, \tag{S6}$$

which reduces to a straight segment for $\kappa = 0$. $N = 10$ SPs were used per segment, and each segment is attached to the end frame of its parent.

- **Bevel tip (SN):** the nonholonomic model [4]; the SPs are the path traced by the needle tip (Algorithm S2).

- **Closed form (PSA):** the kinematic model of [5], evaluated at evenly spaced normalized positions $\xi$ along each segment (Algorithm S2).

- **Rigid units (SpiRob [6]):** a chain of rigid units connected by revolute joints; the SPs of its two side curves are points fixed on each unit, scaled by the unit size and transformed by the joint transforms from the kinematics manager (Algorithm S2).

Table S3: SP generation of the example robots in Fig. 5(c) of the manuscript. SPs: number of SPs per segment (per side curve for the SpiRob).

| Robot | SP model | SPs | Segments and inputs |
|---|---|---|---|
| TDR | PCC | 10 | one 200 mm segment, $\theta(t) = \frac{\pi}{2}\sin(2\pi t)$, $\kappa = \theta/\ell$, $\phi = \theta$ |
| CM | PCC | 10 | straight base + three 125 mm segments; 12 wrist/gripper joint values |
| CTR | PCC | 10 | three arcs of radius 200 mm, extended and retracted in sequence |
| NCTR | PCC | 10 | three straight bases + three bending tubes (100, 100, 60 mm) |
| SC | PCC | 10 | three segments (200, 150, 100 mm); $(\kappa, \phi, \ell)$ from tendon lengths [7] |
| SN | bevel tip | 10 | tip path integrated on $SE(3)$, resampled at equal arc length |
| PSA | closed form | 11 | three segments; $\xi = 0, 0.1, \ldots, 1$ and end frames |
| SpiRob | rigid units | 33 | 15 revolute joints; two side curves |

**Algorithm S2** SP generation of the robots that do not follow the PCC model

**SN (bevel-tip needle)**
**Require:** curvature $\kappa_{\mathrm{n}}$, insertion speed $u_1$, rotation speed $u_2$, time step $\Delta t$, number of SPs $N$
$\mathbf{V}_1 \leftarrow [\mathbf{e}_3;\ \kappa_{\mathrm{n}}\mathbf{e}_1]$, $\mathbf{V}_2 \leftarrow [\mathbf{0};\ \mathbf{e}_3]$ $\triangleright$ insertion and axial rotation twists
$\mathbf{g}_0 \leftarrow \mathbf{I}_4$
**for** each update $k$ **do**
    $\mathbf{g}_{k+1} \leftarrow \mathbf{g}_k \exp\big((u_1\mathbf{V}_1 + u_2\mathbf{V}_2)^{\wedge}\,\Delta t\big)$ $\triangleright$ tip pose
    SPs $\leftarrow N$ points resampled at equal arc length from the tip positions of $\mathbf{g}_0, \ldots, \mathbf{g}_{k+1}$
    joint value (needle rotation) $\leftarrow \sum u_2\,\Delta t$
**end for**

**PSA (pneumatic soft arm)**
**Require:** actuator elongations $\mathbf{q}_j$, segment length $L_0$, actuator radius $r_j$ of segment $j$
**for** each segment $j$ **do**
    $(\mathbf{R}_j(\xi), \mathbf{p}_j(\xi)) \leftarrow$ closed-form forward kinematics [5], $\xi = 0, 0.1, \ldots, 1$
    $\mathrm{SPs}_j \leftarrow \{\mathbf{p}_j(\xi)\}$; end $\mathrm{frame}_j \leftarrow (\mathbf{R}_j(1), \mathbf{p}_j(1))$
**end for**

**SpiRob (spiral-shaped robot)**
**Require:** joint angles $q_1, \ldots, q_{15}$, unit scale factors $\lambda_1, \ldots, \lambda_{15}$, side points $\mathbf{a}_{1,2}^{\pm}$ on the base unit
update the 15 revolute joints with $q_i$ (kinematics manager)
**for** each unit $i$ **do**
    $\mathbf{T}_i \leftarrow$ transform of joint $i$ relative to the robot base
    $\mathrm{SPs}^{\pm} \leftarrow \mathrm{SPs}^{\pm} \cup \{\mathbf{T}_i(\lambda_i\mathbf{a}_1^{\pm}),\ \mathbf{T}_i(\lambda_i\mathbf{a}_2^{\pm})\}$ $\triangleright$ left (+) and right (−) side curves
**end for**

# References


[1] L. Piegl and W. Tiller, *The NURBS Book*, 2nd ed. Berlin, Germany: Springer, 1997.

[2] C. Della Santina and D. Rus, “Control oriented modeling of soft robots: The polynomial curvature case,” *IEEE Robotics and Automation Letters*, vol. 5, no. 2, pp. 290–298, 2020.

[3] J. Tokuda, G. S. Fischer, X. Papademetris, Z. Yaniv, L. Ibanez, P. Cheng, H. Liu, J. Blevins, J. Arata, A. J. Golby *et al.*, “OpenIGTLink: An open network protocol for image-guided therapy environment,” *Int. J. Med. Robot. Comput. Assist. Surg.*, vol. 5, no. 4, pp. 423–434, 2009.

[4] R. J. Webster III, J. S. Kim, N. J. Cowan, G. S. Chirikjian, and A. M. Okamura, “Nonholonomic modeling of needle steering,” *Int. J. Robot. Res.*, vol. 25, no. 5–6, pp. 509–525, 2006.

[5] M. Azizkhani, S. Kousik, and Y. Chen, “Dynamic task space control of redundant pneumatically actuated soft robot,” *IEEE Robot. Autom. Lett.*, vol. 10, no. 6, pp. 6408–6415, 2025.

[6] Z. Wang, N. M. Freris, and X. Wei, “SpiRobs: Logarithmic spiral-shaped robots for versatile grasping across scales,” *Device*, vol. 3, no. 4, p. 100646, 2025.

[7] R. J. Webster III and B. A. Jones, “Design and kinematic modeling of constant curvature continuum robots: A review,” *Int. J. Robot. Res.*, vol. 29, no. 13, pp. 1661–1683, 2010.



\end{document}